\pdfoutput=1

\documentclass[11pt]{article}

\usepackage[final]{acl}

\usepackage{times}
\usepackage{latexsym}
\usepackage{amsmath}
\usepackage{amssymb}
\usepackage{booktabs}
\usepackage{array}
\usepackage{float}
\usepackage{graphicx}
\usepackage{microtype}
\usepackage{inconsolata}
\usepackage{color,soul}
\usepackage{paralist}

\usepackage{rotating}
\usepackage{tabularray}
\usepackage{comment}
\usepackage[most]{tcolorbox}
\usepackage{fvextra}
\usepackage{caption}
\usepackage{enumitem}

\makeatletter
\let\ACLk@begin\begin \let\ACLk@end\end
\let\ACLk@endabstract\endabstract \let\ACLk@verb\verb
\makeatother
\usepackage{arabtex}
\usepackage{utf8}
\setcode{utf8}
\makeatletter
\let\begin\ACLk@begin \let\end\ACLk@end
\let\endabstract\ACLk@endabstract \let\verb\ACLk@verb
\makeatother

\usepackage[T1]{fontenc}
\usepackage{xspace}
\newcommand{\sysname}{\emph{GenEAES}\xspace}

\title{Feedback2Score: Checklist-Based Reinforcement Learning for Feedback and Trait Essay Scoring}

\title{Feedback2Score: Reinforcement Learning Model for Generative Feedback and Trait Scoring of Student Essays}

\title{GenEAES: A Framework for Generative Explainable Essay Scoring \\using Reinforcement Learning}

\author{
   \textbf{Marwan Sayed}, \textbf{Sohaila Eltanbouly}, \textbf{Tamer Elsayed}\\
  Computer Science and Engineering Department, Qatar University
  \\
  \texttt{\{me2104862, se1403101, telsayed\}@qu.edu.qa}
}

\begin{document}
\maketitle

\begin{abstract}
Automated Essay Scoring (AES) systems typically provide numerical scores without explaining the score or how a student can improve. Although LLMs can generate feedback, prompting large models is costly, while supervised distillation mainly teaches smaller models to imitate fixed demonstrations. 
We propose \sysname, a reinforcement learning framework for cross-prompt trait scoring that trains a small LLM to jointly generate feedback and predict a trait score. The model is warm-started through supervised fine-tuning on teacher-generated demonstrations and then optimized with DAPO using rewards for exact and graded scoring accuracy, and feedback quality assessed through rubric-specific and trait-generic checklists.
We evaluate the framework on Arabic AES for the development and mechanics traits, achieving state-of-the-art performance on development and competitive performance on mechanics, while generating rubric-grounded feedback.

\end{abstract}

\section{Introduction}

Automated Essay Scoring (AES) has received increasing attention because of its potential to automatically assess students’ written essays, reduce teachers’ grading workload, and provide students with timely summative feedback on their writing. 
AES systems typically assign either a holistic score, or a trait-specific score, such as for organization, grammar, or mechanics.
However, a score alone is difficult to interpret because it does not explain why it was assigned or how the student can improve the essay. 
Recent LLM-based work addresses this limitation following two main directions:
using the generative capabilities of LLMs to generate rationales alongside scores \cite{stahl-etal-2024-exploring,chu-etal-2025-rationale}, or distilling the reasoning and scoring behavior of a larger teacher LLM into a smaller model through supervised fine-tuning \cite{li-etal-2023-distilling-chatgpt,teach2Reason}. However, direct prompting can be costly and may produce inconsistent feedback, while distillation mainly teaches the student to imitate fixed demonstrations rather than directly optimize its outputs.


Reinforcement learning (RL) provides a promising direction for overcoming these limitations by directly optimizing models with task-specific signals.
Previous AES studies have used RL to optimize scoring based on Quadratic Weighted Kappa (QWK) \cite{wang-etal-2018-automatic}, multiple scoring-aware rewards for multi-trait scoring \cite{do2024samrl}, and consistency between predicted scores and generated feedback \cite{li-pan-2025-ceaes}. More broadly, recent work has shown that rubric- and checklist-based rewards can offer strong performance and provide fine-grained supervision for open-ended LLM outputs \citep{gunjal2026rubrics,viswanathan2026checklists}.
This is well suited to AES, where scoring rubrics grade essay quality while binary checklist rewards can verify whether generated feedback grounds its assessment in the rubric and justifies the assigned score.

Building on this motivation, we propose \textbf{Gen}erative \textbf{E}xplainable \textbf{A}utomated \textbf{E}ssay \textbf{S}coring, \sysname,\footnote{Pronounced as `Genius', but spelled differently.} an RL framework for cross-prompt AES that trains a small LLM to jointly generate rubric-grounded feedback and predict a trait score in a single output. The model is first fine-tuned on
demonstrations generated by a teacher LLM with access to the human-assigned score. We then optimize the model using DAPO \cite{yu2025dapo} with a task-specific reward that combines three components: a format reward that enforces the required output structure and score range, a score reward that considers both exact agreement and the distance from the gold score, and a feedback quality reward based on rubric-specific and trait-generic checklist criteria. By training across prompts, the framework aims to learn scoring and feedback behavior that generalizes to unseen writing prompts, while directly optimizing both scoring accuracy and the quality of the feedback. 

Our contribution in this work is four-fold:

\begin{enumerate}[noitemsep]
    \item We propose \sysname, an RL framework for cross-prompt trait scoring that trains a small LLM to jointly generate rubric-grounded feedback and predict a trait score. The framework uses a task-specific reward that combines exact and graded scoring accuracy with feedback quality assessed through rubric-specific and trait-generic checklist criteria.
    \item We show that \sysname achieves state-of-the-art (SOTA) cross-prompt Arabic AES performance for the development trait and competitive performance for mechanics, while also generating rubric-grounded feedback.
    \item We conduct extensive analyses of training-stage contributions, scoring failures, feedback quality, and score stabilization during feedback generation.
    \item We release our code, generated teacher demonstrations, and model feedback to support reproducibility and further research on interpretable Arabic AES.\footnote{\url{https://github.com/Maroibo/GenEAES}}
\end{enumerate}

The remainder of this paper is organized as follows. Section \ref{sec:related-work} discusses the related work. Section \ref{sec:method} details our proposed \sysname{} framework. Section \ref{sec:setup} discusses our experimental setup. Section \ref{sec:results} presents the results and analysis. Finally, Section \ref{sec:conclusion} concludes our work. 


\section{Related Work} \label{sec:related-work}

In this section, we review prior work on feedback generation and RL in AES.

\paragraph{AES with Feedback Generation}
Recent work on interpretable AES has mainly followed two directions: prompting large LLMs and distilling their capabilities into smaller models. Prompting-based studies generate scores together with rationales or feedback, including joint scoring and feedback generation \citep{stahl-etal-2024-exploring}, score-conditioned feedback \citep{han-etal-2024-llm}, and multi-agent scoring \citep{jang-etal-2025-llm}. 
Distillation-based approaches train smaller models using teacher-generated supervision, either to jointly produce scores and rationales \citep{li-etal-2023-distilling-chatgpt,teach2Reason} or to use generated rationales as additional inputs for multi-trait scoring \citep{chu-etal-2025-rationale}. 
More recently, FeedEval evaluates feedback quality in terms of specificity, helpfulness, and validity, and uses these evaluations to select higher-quality feedback for scoring \citep{chu-etal-2026-feedeval}, while PsyScore combines trait-adaptive scoring with proficiency-aware feedback generation \citep{xia-etal-2026-psyscore}.
\citet{misgna2026leafpp} also introduced LEAF++, an English dataset pairing essay feedback with trait scores, and examined score--feedback alignment through LLM prompting and fine-tuning.

\paragraph{RL for AES}
RL remains relatively underexplored in AES. \citet{wang-etal-2018-automatic} pioneered its use by jointly scoring a batch of essays and applying the REINFORCE algorithm with batch-level QWK as the reward. \citet{do2024samrl} later proposed Scoring-aware Multi-reward Reinforcement Learning (SaMRL) for multi-trait AES, which autoregressively generates trait scores and optimizes them with PPO using bidirectional QWK and an MSE-based penalty. More recently, \citet{li-pan-2025-ceaes} introduced CEAES, a bidirectional RL framework that jointly improves score prediction and feedback generation by encouraging consistency between the generated feedback and predicted scores.

Despite this progress, existing approaches do not jointly train a small model to generate feedback and predict scores using an explicit feedback-quality objective. Prompting-based methods rely on large LLMs at inference time, while work with smaller LLMs has mainly focused on scoring or imitating fixed teacher demonstrations.
Moreover, existing RL work has focused largely on scoring accuracy or score–feedback consistency, with limited attention to feedback quality. Most studies also use prompt-specific English settings. 
We address these gaps by training a small LLM for cross-prompt trait scoring with rewards that jointly optimize scoring accuracy and rubric-grounded feedback quality.


\begin{figure*}
    \centering
    \includegraphics[width=1\linewidth]{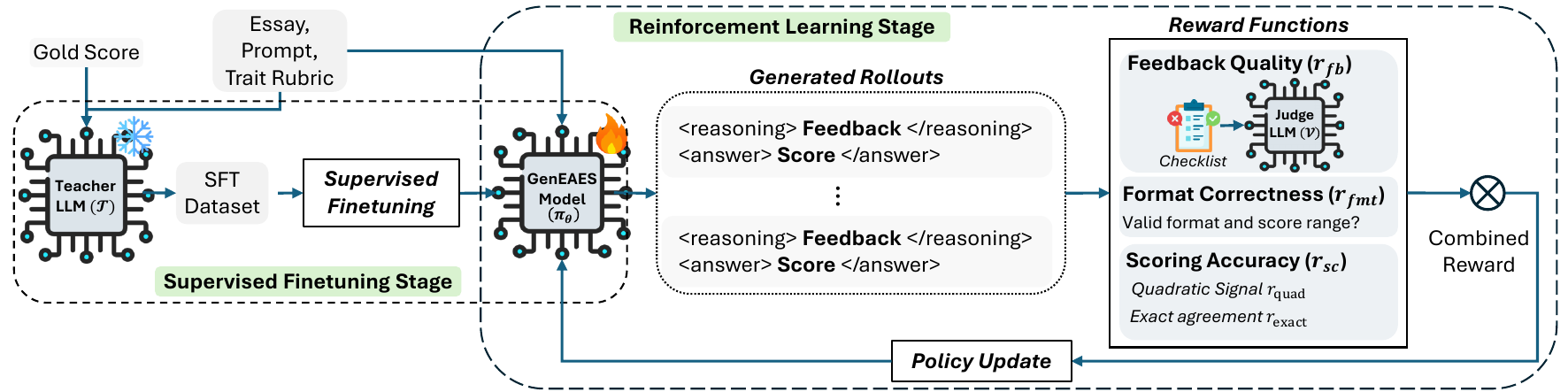}
    \caption{Overview of our \sysname framework: A small student policy $\pi_\theta$ is first fine-tuned on feedback-and-score demonstrations from a teacher LLM $\mathcal{T}$, then optimized with RL using a combined reward for output format, scoring accuracy, and checklist-based feedback quality.}
    \label{fig:overview}
\end{figure*}

\section{\sysname Framework}
\label{sec:method}
We approach cross-prompt trait scoring as a generation task and propose \sysname, which produces rubric-grounded feedback before the corresponding trait score.
As shown in Figure~\ref{fig:overview}, the model is trained in two stages.
A \textbf{supervised fine-tuning} (SFT) stage 
first distills feedback-and-score demonstrations from a capable teacher into a smaller student policy, giving it a reliable starting behavior. \textbf{RL} then optimizes that policy directly against a reward that couples the quality of the feedback with the score accuracy. We formalize the task in Section~\ref{sec:problem}, describe the SFT stage in Section~\ref{sec:sft}, and present the RL stage along with its reward design in Section~\ref{sec:rl}. The LLM prompts used throughout the pipeline are provided in Appendix~\ref{app:prompt-templates}.

\subsection{Problem Formulation}
\label{sec:problem}

Each scoring instance is a triple $(p, r_t, e)$: a writing prompt $p$, the rubric $r_t$ for a target trait $t$, and an essay $e$ written for $p$. The rubric $r_t$ defines the criteria for trait $t$ and its score range $\{l_t, \dots, h_t\}$, where each essay $e$ is associated with a gold trait score $s^{*}_{e,t} \in \{l_t, \dots, h_t\}$.
In the cross-prompt setting, the model $\mathcal{M}$ is trained on a set of source prompts $P_{src}$ and evaluated on essays written for a prompt held out from training $p_{trg} \notin P_{src}$.

We define the scorer $\mathcal{M}$ as a \textit{generative model} with the function:
\begin{equation}
\mathcal{M} : (p,\, r_t,\, e) \;\longmapsto\; (\,f_{e,t},\; \hat{s}_{e,t}\,)
\label{eq:output}
\end{equation}
where $\hat{s}_{e,t} \in \{l_t, \dots, h_t\}$ is the predicted trait score and
$f_{e,t}$ is the generated trait-specific \emph{feedback}. 
The feedback is user-facing rather than an internal reasoning trace: it is 
structured as strengths and weaknesses, where the strengths point to evidence in the essay that meets the criteria of the rubric $r_t$, and the weaknesses identify what keeps the essay from a higher score.
We format the output so that the feedback $f_{e,t}$ precedes the predicted score $\hat{s}_{e,t}$ to improve transparency by pairing each score with an explicit rubric-grounded assessment.

\subsection{Supervised Fine-Tuning Stage}
\label{sec:sft}

A directly prompted small LLM is not a reliable starting point for jointly generating feedback and predicting a trait score, as it may fail to follow the required format, offer feedback that is not grounded in the rubric, or assign an unreliable score. These limitations are particularly
problematic for the subsequent RL stage, which requires the initial policy to produce sufficiently valid and diverse outputs to provide a useful reward signal. 
When the starting policy is weak, samples generated for the same input may collapse to near-identical, low-quality outputs with little reward variance, and therefore a weak gradient signal \citep{shao2024deepseekmath,yu2025dapo}. As a result, early RL updates may focus on learning basic format and score-scale adherence rather than improving scoring accuracy \cite{guo2025deepseekr1}.
To enable efficient scoring with a small LLM, we follow the practice of preceding the RL stage with an SFT stage \citep{ouyang2022instructgpt,guo2025deepseekr1}, 
which initializes the policy from high-quality demonstrations.

We generate the demonstrations using a capable teacher LLM with privileged access to the gold scores. Conditioning on a gold score lets the teacher reason backward from a known-correct score rather than justify its own guess \citep{zelikman2022star}, so the feedback stays consistent with the human score. A student model is then trained to imitate these traces \citep{guo2025deepseekr1}.
For each training instance $(p, r_t, e)$ with gold score $s^{*}_{e,t}$, the teacher $\mathcal{T}$ produces feedback conditioned on the prompt, rubric, essay, and gold score:
\begin{equation}
f^{*}_{e,t} = \mathcal{T}(p,\, r_t,\, e,\, s^{*}_{e,t})
\label{eq:teacher}
\end{equation}

Pairing the generated feedback with the gold score $s^{*}_{e,t}$ using the output format of Equation~\ref{eq:output} gives the demonstration target $y^{*}_{e,t} = (f^{*}_{e,t},\, s^{*}_{e,t})$. We keep only well-formed generations, forming the supervised dataset $\mathcal{D}_{\mathrm{SFT}} = \{\,(x,\, y^{*}_{e,t})\,\}$ with input $x = (p, r_t, e)$, and fine-tune the student policy $\pi_\theta$ to minimize the negative log-likelihood of the target given the input:
\begin{equation}
\mathcal{L}_{\mathrm{SFT}}(\theta)
= - \!\!\! \sum_{(x,\, y^{*}_{e,t}) \in \mathcal{D}_{\mathrm{SFT}}} \!\!\!
\log \pi_\theta\!\left(y^{*}_{e,t} \mid x\right)
\label{eq:sft}
\end{equation}
The SFT policy produces well-formed, rubric-grounded feedback and valid scores,
giving RL a suitable starting point from which it can focus on improving scoring accuracy and feedback quality.

\subsection{Reinforcement Learning Stage}
\label{sec:rl}



In the second stage, we further optimize the SFT policy using DAPO \citep{yu2025dapo}, 
a group-based RL algorithm that samples multiple outputs for the same input and evaluates each output relative to the rewards of the group. DAPO uses token-level optimization and asymmetric clipping, together with dynamic sampling and overlong reward shaping, to improve training stability. 
Further background and the full objective are provided in Appendix~\ref{app:background}.
Our only modification to DAPO is that we retain the Kullback-Leibler regularization term $\beta\, D_{\mathrm{KL}}(\pi_\theta \,\|\, \pi_{\mathrm{ref}})$, where $\beta$ is the regularization coefficient and $\pi_{\mathrm{ref}}$ is the reference policy. We initialize $\pi_{\mathrm{ref}}$ from the SFT model and periodically resynchronize it with the updated policy to help preserve the feedback and scoring behavior learned during the SFT stage while allowing the policy to improve its accuracy through RL.

For each training instance $x = (p, r_t, e)$, we sample a group of feedback-and-score outputs from the current policy. Each output is evaluated with the reward function.
Since the reward is the only learning signal in this stage, it must account for whether the output is well formed, whether the predicted score agrees with the human-assigned score, and whether the generated feedback is of high quality. 
We therefore define three reward components, described below and combined in Equation~\ref{eq:reward}.

\paragraph{Format reward.}
An output $o$ is considered well-formed if it can be parsed into feedback and a score following the format defined in Equation~\ref{eq:output}, and if the predicted score $\hat{s}$ lies within the
trait scale $\{l_t, \dots, h_t\}$. The format reward captures these two conditions as follows:
\begin{equation}
r_{\mathrm{fmt}} =
\begin{cases}
1 & \text{if } o \text{ is well-formed}, \\
0 & \text{otherwise}
\end{cases}
\label{eq:format}
\end{equation}
This reward term judges only the output structure and the validity of the score range, 
regardless of whether the score is correct.

\paragraph{Score reward.}
The original DAPO uses
a rule-based verifier that checks the predicted answer against a reference and returns  a binary correct-or-incorrect reward
\citep{yu2025dapo}. 
This exact-match reward is suitable for domains such as mathematics or code, where an answer is either right or wrong. 
In AES, the score lies on a graded scale, where a one-point prediction error is closer to the human score than a larger error,
yet an exact-match reward treats both cases identically and provides no learning signals for near-correct predictions.
The evaluation metric for AES reflects this graded structure, as QWK assigns partial agreement to near misses
\citep{do2024samrl}. We therefore retain the exact-match term of the DAPO
reward and add a graded term that rewards proximity to the gold score. 
The graded term $r_{\mathrm{quad}}$ decreases quadratically with the distance between the predicted score $\hat{s}$ and the gold score $s^*$, 
while the exact-match term $r_{\mathrm{exact}}$ assigns $+1$ on an exactly correct prediction and $-1$ otherwise.

\begin{equation}
\begin{aligned}
r_{\mathrm{quad}} &= 1 - \frac{(\hat{s}-s^*)^2}{(h_t-l_t)^2}, \\[4pt]
r_{\mathrm{exact}} &=
\begin{cases}
+1 & \text{if } \hat{s} = s^*, \\
-1 & \text{otherwise}
\end{cases}
\end{aligned}
\label{eq:score-terms}
\end{equation}

The score reward combines the two as follows: 
\begin{equation}
r_{\mathrm{sc}} = \lambda\, r_{\mathrm{quad}} + (1-\lambda)\, r_{\mathrm{exact}}
\label{eq:score}
\end{equation}
The weight $\lambda$ controls the balance between the two terms.
$r_{\mathrm{exact}}$ encourages the policy to predict the correct score, while $r_{\mathrm{quad}}$ provides a denser learning signal that decreases as the prediction moves farther from the gold score.

\paragraph{Feedback quality reward.}

The score reward evaluates the predicted score, but not the feedback that justifies it.
Recent work has shown that rubric- and checklist-based rewards provide fine-grained supervision for open-ended LLM outputs
\citep{gunjal2026rubrics,viswanathan2026checklists}.
In AES, the trait rubric $r_t$ grades essay quality across score levels, while our checklist evaluates the generated feedback itself.
Instead of assigning a multi-level rubric score to the feedback, a judge model $\mathcal{V}$ receives the writing prompt $p$, rubric $r_t$, essay $e$, generated feedback $f_{e,t}$, and predicted score $\hat{s}_{e,t}$, and evaluates $K = 13$ binary yes/no items organized into \textit{two layers}.

The first layer contains four \emph{rubric-specific} items that check whether the feedback assesses the substance of the target trait. To derive these items, we examine how the rubric $r_t$ distinguishes between adjacent score levels.
Each level describes the same small set of writing aspects at different proficiency levels. We identify these aspects and formulate one binary item per aspect, asking whether the feedback takes an essay-grounded position on it.

The second layer contains nine \emph{trait-generic} items derived from a teacher-reviewed feedback rubric covering evidence grounding, usefulness, and readability, decomposed into explicit binary checks on the form and faithfulness of the feedback.
They check whether the feedback uses essay evidence, links judgments to evidence, balances strengths and weaknesses, matches and justifies the assigned score, avoids generic boilerplate, and is linguistically sound and coherent. The full checklist is provided in Appendix~\ref{app:checklist}.


For each checklist item $k$, the judge returns a binary value $c_k \in \{0, 1\}$, where $c_k=1$ if the criterion is satisfied, and $0$ otherwise. The feedback quality reward is computed as follows:
\begin{equation}
    r_{\mathrm{fb}} = \frac{1}{K} \sum_{k=1}^{K} c_k
\end{equation}
which averages the checklist values and normalizes the reward to $[0, 1]$.
Because the rubric-specific layer is derived from $r_t$, the reward adapts to the trait being scored. In addition, because $\mathcal{V}$ judges the feedback without access to the gold score, it provides a learning signal for the feedback quality that is not captured by the score reward.

\paragraph{Total reward.}
The reward for each output combines the three components into a single scalar, with non-negative weights $w_{\mathrm{sc}}$, $w_{\mathrm{fb}}$, and $w_{\mathrm{fmt}}$,
\begin{equation}
R = w_{\mathrm{sc}}\, r_{\mathrm{sc}} + w_{\mathrm{fb}}\, r_{\mathrm{fb}}
+ w_{\mathrm{fmt}}\, r_{\mathrm{fmt}}
\label{eq:reward}
\end{equation}

We add the components rather than using the format reward to gate the score and feedback rewards.
Under group-relative normalization, gating would assign zero reward to malformed outputs and discard potentially useful learning signals. With an additive formulation, each reward component contributes independently to the overall reward.
For example, an output whose feedback-before-score structure is malformed but still contains a parsable score receives its full score signal while losing only the format reward. 
For the case when no score can be parsed,  both the score and format rewards fall to their minimum values.
In this way, each error is reflected in the reward component associated with it. Optimizing $R$ with the objective of DAPO
yields the final scorer $\mathcal{M}$, which takes a prompt, trait rubric, and essay as input and generates feedback together with a trait score for the essay.

\section{Experimental Setup}
\label{sec:setup}

This section describes the training and evaluation setup, including the dataset, models and hyperparameters, baselines, and evaluation metrics.


\paragraph{Dataset}
\label{sec:dataset}

We experiment on LAILA \citep{bashendy-etal-2026-laila}, the largest available Arabic AES dataset, with 7,859 essays written by native high-school students across 8 prompts and annotated for 7 traits. We focus on the \textit{Development} (DEV) and \textit{Mechanics} (MEC) traits, both scored on a 0--5 scale. 
The two traits require different types of evidence: DEV assessment depends on the essay as a whole and how ideas are developed, whereas MEC assessment can be tied to individual errors, such as a misspelled word or missing punctuation.
Evaluating \sysname on both therefore tests its generalizability across two different scenarios.

We follow the released cross-prompt splits, using an 8-fold leave-one-prompt-out cross-validation with five training prompts, two development prompts, and one \textit{unseen} test prompt per fold. All models and checkpoints are selected based on the development set.


\paragraph{Model Selection and Hyperparameters}
\label{sec:hyperparams}

We use Qwen3-1.7B \citep{qwen3} (hereafter Qwen-1.7B) as the student policy $\pi_\theta$, the highest-ranked model (at the time of experiments) under 2B parameters on the Arabic LLM Leaderboard,\footnote{\url{https://huggingface.co/spaces/silma-ai/Arabic-LLM-Leaderboard}} representing a strong 
starting point that remains inexpensive to train and serve. 
We use Gemma-4-31B-it \cite{gemma2026gemma4} (hereafter Gemma-31B) as the teacher model $\mathcal{T}$ during SFT and as the feedback judge $\mathcal{V}$ during RL.
According to the leaderboard, it is the top-ranked medium model and performs competitively with larger frontier models.
In the SFT stage, the teacher generates one feedback-and-score demonstration per training essay using the gold score, and the resulting SFT model initializes the RL stage. 
We select checkpoints based on the average development-set QWK and feedback-quality score.
The implementation and hyperparameter details are provided in Appendix~\ref{app:training-details}.

\begin{table*}[h]
\centering\small
\begin{tblr}{
  width = \linewidth,
  row{1} = {font=\bfseries},
  rowsep = 0pt,
  column{3} = {c},
  column{4} = {c},
  column{5} = {c},
  column{6} = {c},
  column{7} = {c},
  column{8} = {c},
  column{9} = {c},
  column{10} = {c},
  column{11} = {c},
  column{12} = {c},
  column{13} = {c},
  cell{2}{1} = {r=10}{font=\itshape},
  cell{5}{4} = {font=\bfseries},
  cell{5}{7} = {font=\bfseries},
  cell{5}{9} = {font=\bfseries},
  cell{10}{10} = {font=\bfseries},
  cell{11}{5} = {font=\bfseries},
  cell{11}{6} = {font=\bfseries},
  cell{11}{8} = {font=\bfseries},
  cell{11}{11} = {font=\bfseries},
  cell{11}{12} = {font=\bfseries},
  cell{11}{13} = {font=\bfseries},
  cell{12}{1} = {r=10}{font=\itshape},
  cell{15}{4} = {font=\bfseries},
  cell{15}{8} = {font=\bfseries},
  cell{16}{13} = {font=\bfseries},
  cell{19}{10} = {font=\bfseries},
  cell{19}{11} = {font=\bfseries},
  cell{20}{12} = {font=\bfseries},
  cell{21}{5} = {font=\bfseries},
  cell{21}{6} = {font=\bfseries},
  cell{21}{7} = {font=\bfseries},
  cell{21}{9} = {font=\bfseries},
  hline{2,12} = {1}{},
  hline{2,12} = {2-13}{0.03em},
  hline{7,10,17,20} = {2-13}{},
  hline{1,22} = {-}{},
}
Trait & Model & FB & P1 & P2 & P3 & P4 & P5 & P6 & P7 & P8 & Avg. & FB$^Q$\\
\begin{sideways}\textit{Development (DEV)}\end{sideways} & Qwen-1.7B$^0$ & $\times$ & 0.440 & 0.290 & 0.144 & 0.097 & 0.572 & 0.393 & 0.450 & 0.329 & 0.339 & –\\
 & Gemma-31B$^0$ & $\times$ & 0.802 & 0.649 & 0.623 & 0.714 & 0.710 & 0.750 & 0.661 & 0.657 & 0.696 & –\\
 & Qwen-1.7B$^{fs}$ & $\times$ & 0.263 & 0.188 & 0.209 & 0.145 & 0.432 & 0.213 & 0.237 & 0.261 & 0.243 & –\\
 & Gemma-31B$^{fs}$ & $\times$ & 0.806 & 0.700 & 0.658 & 0.752 & 0.744 & 0.782 & 0.717 & 0.669 & 0.729 & –\\
 & Gemma-31B$^{F\rightarrow S}$ & \checkmark & 0.708 & 0.694 & 0.702 & 0.715 & 0.700 & 0.754 & 0.629 & 0.690 & 0.699 & 0.909\\
 & TRATES & $\times$ & 0.529 & 0.741 & 0.716 & 0.526 & 0.693 & 0.727 & 0.603 & 0.681 & 0.652 & –\\
 & MOOSE & $\times$ & 0.464 & 0.650 & 0.637 & 0.592 & 0.455 & 0.664 & 0.607 & 0.614 & 0.585 & –\\
 & MAPLE & $\times$ & 0.553 & 0.547 & 0.665 & 0.561 & 0.528 & 0.763 & 0.661 & 0.574 & 0.607 & –\\
 & Qwen-1.7B$^{\mathrm{SFT}}$ & \checkmark & 0.599 & 0.722 & 0.711 & 0.695 & 0.757 & 0.781 & 0.783 & 0.690 & 0.717 & 0.927\\
 & \sysname & \checkmark & 0.619 & 0.759 & 0.746 & 0.739 & 0.771 & 0.749 & 0.768 & 0.741 & 0.736 & 0.964\\
\begin{sideways}\textit{Mechanics (MEC)}\end{sideways} & Qwen-1.7B$^0$ & $\times$ & 0.288 & 0.254 & 0.278 & 0.258 & 0.457 & 0.359 & 0.425 & 0.312 & 0.329 & –\\
 & Gemma-31B$^0$ & $\times$ & 0.354 & 0.535 & 0.571 & 0.643 & 0.518 & 0.622 & 0.433 & 0.518 & 0.524 & –\\
 & Qwen-1.7B$^{fs}$ & $\times$ & 0.145 & 0.150 & 0.262 & 0.150 & 0.322 & 0.216 & 0.200 & 0.190 & 0.204 & –\\
 & Gemma-31B$^{fs}$ & $\times$ & 0.561 & 0.674 & 0.654 & 0.720 & 0.606 & 0.720 & 0.576 & 0.622 & 0.642 & –\\
 & Gemma-31B$^{F\rightarrow S}$ & \checkmark & 0.351 & 0.569 & 0.676 & 0.690 & 0.560 & 0.671 & 0.491 & 0.550 & 0.570 & 0.893\\
 & TRATES & $\times$ & 0.418 & 0.635 & 0.733 & 0.691 & 0.435 & 0.682 & 0.598 & 0.673 & 0.608 & –\\
 & MOOSE & $\times$ & 0.405 & 0.620 & 0.696 & 0.641 & 0.378 & 0.655 & 0.637 & 0.653 & 0.586 & –\\
 & MAPLE & $\times$ & 0.515 & 0.614 & 0.752 & 0.660 & 0.477 & 0.653 & 0.700 & 0.697 & 0.634 & –\\
 & Qwen-1.7B$^{\mathrm{SFT}}$ & \checkmark & 0.437 & 0.687 & 0.760 & 0.672 & 0.573 & 0.725 & 0.668 & 0.644 & 0.646 & 0.832\\
 & \sysname & \checkmark & 0.457 & 0.726 & 0.787 & 0.722 & 0.588 & 0.728 & 0.687 & 0.342 & 0.630 & 0.881
\end{tblr}
\caption{QWK performance on LAILA's test prompts. FB marks feedback-producing models and FB$^Q$ indicates the quality score of their feedback. \textbf{Bold} values indicate the best performance per trait.}
\label{tab:qwk}
\end{table*}

\paragraph{Baselines}
\label{sec:baselines}


We compare \sysname against four baseline groups:
\begin{inparaenum}[(1)]
\item \textbf{Zero-shot (LLM$^{0}$) and few-shot (LLM$^{{fs}}$):}
Qwen-1.7B and Gemma-31B in zero-shot and five-shot settings;
\item \textbf{Feedback-and-score baseline (Gemma-31B$^{F\rightarrow S}$)}: 
Gemma-31B prompted to generate feedback followed by a score without access to the gold score;
\item \textbf{SOTA AES models}:
TRATES \citep{eltanbouly-etal-2025-trates}, MOOSE \citep{chen-etal-2025-moose}, and MAPLE \citep{albatarni-etal-2026-maple}; and
\item \textbf{SFT model (Qwen-1.7B$^{\mathrm{SFT}}$)}:
the Qwen-1.7B checkpoint obtained after SFT, used to measure the gain from the RL stage.
\end{inparaenum} 
Further details about the baselines are provided in Appendix~\ref{app:baselines}.




\paragraph{Evaluation Metric}
\label{sec:evaluation}
Following prior work on LAILA, we report QWK
\citep{cohen1968weighted}, a widely adopted AES metric that quantifies agreement
between human scores and system predictions. 
For models that generate feedback, we report a feedback quality score (FB$^Q$): the fraction of the binary criteria of Section~\ref{sec:rl} credited by the judge, averaged over essays. To avoid self-bias with the RL reward judge $\mathcal{V}$, we evaluate FB$^Q$ using Jais-3-375B-A23B \citep{ifm2026jais3} (hereafter Jais-3-375B) with greedy decoding and high reasoning effort.

\section{Evaluation and Discussion}
\label{sec:results}
In this section, we discuss our experimental results, addressing four
research questions:
\textbf{RQ1:} What is the contribution of each training stage to scoring performance? (\S\ref{sec:results-stages}), 
\textbf{RQ2:} How does \sysname compare to prompted LLMs and SOTA models? (\S\ref{sec:results-scoring}),
\textbf{RQ3:} How do frontier LLMs judge the quality of the feedback generated by \sysname? (\S\ref{sec:results-feedback}), 
and \textbf{RQ4:} Is the predicted score decided before or while the feedback is written? (\S\ref{sec:results-cot}).

\subsection{Effect of Training Stages (RQ1)}
\label{sec:results-stages}
Table~\ref{tab:qwk} shows that the SFT stage accounts for most of the gain, where Qwen-1.7B$^{\mathrm{SFT}}$ outperforms the zero-shot model by 37.8 QWK points on DEV and 31.7 on MEC. \sysname further improves over Qwen-1.7B$^{\mathrm{SFT}}$ on 6 of the 8 prompts on DEV and 7 on MEC. On average, the DEV trait improves by 1.9 points. 
However, for MEC, the average falls 1.6 points below Qwen-1.7B$^{\mathrm{SFT}}$ due to P8, where it loses 30.2 points. 
The drop in P8 reflects a collapse of the policy onto a single score, which
we examine in the failure analysis of Section~\ref{sec:results-scoring}.
Excluding P8, \sysname gains 2.5 points on MEC, in line with its effect on DEV. 
The clearest effect of \sysname is on the generated feedback,
where FB$^Q$ improves by 3.7 points on DEV and 4.9 on MEC. Overall, the SFT stage is responsible for most of the scoring performance, whereas the RL stage contributes mainly to improving the quality of the generated feedback.

\subsection{\sysname{} vs. SOTA (RQ2)}

\label{sec:results-scoring}

\paragraph{Overall Performance}
Table~\ref{tab:qwk} compares \sysname with the baselines.
On DEV, \sysname sets a new SOTA, outperforming TRATES, MAPLE, and MOOSE by 
8.4, 12.9, and 15.1 points, 
respectively, and leading on 4/8 prompts. It also outperforms all prompted LLMs, including Gemma-31B, a model roughly 18 times larger.
This gain comes from training rather than from the feedback-before-score format, where the performance of Gemma-31B$^{F\rightarrow S}$ is close to the zero-shot level.
Meanwhile, \sysname outperforms it in that identical setting by 3.7 QWK points and 5.5 FB$^Q$ points.

On MEC, \sysname outperforms TRATES and MOOSE by 2.2 and 4.4 points, respectively, and performs on par with MAPLE, while Qwen-1.7B$^{\mathrm{SFT}}$ achieves the highest average QWK overall at 0.646, outperforming all prior SOTA models and prompted LLMs.
Compared with the prompted LLMs, \sysname outperforms all baselines except Gemma-31B$^{fs}$, trailing by 1.2 points on average. Nevertheless, \sysname achieves the best performance on 4/8 prompts and improves FB$^Q$ by 4.9 points over Qwen-1.7B$^{\mathrm{SFT}}$, coming within 1.2 points of Gemma-31B$^{F\rightarrow S}$ in FB$^Q$ while outperforming it by 6.0 QWK points.


Overall, few-shot prompting benefits the much larger Gemma-31B model, improving DEV and MEC by 3.3 and 11.8 QWK points, respectively, but reduces Qwen-1.7B performance by 9.6 and 12.5 points. In contrast, task-specific fine-tuning enables the small model to match or surpass the scoring performance of the larger model while achieving comparable or higher feedback quality at a substantially lower model size.

\begin{figure}
    \centering
    \includegraphics[width=1\linewidth]{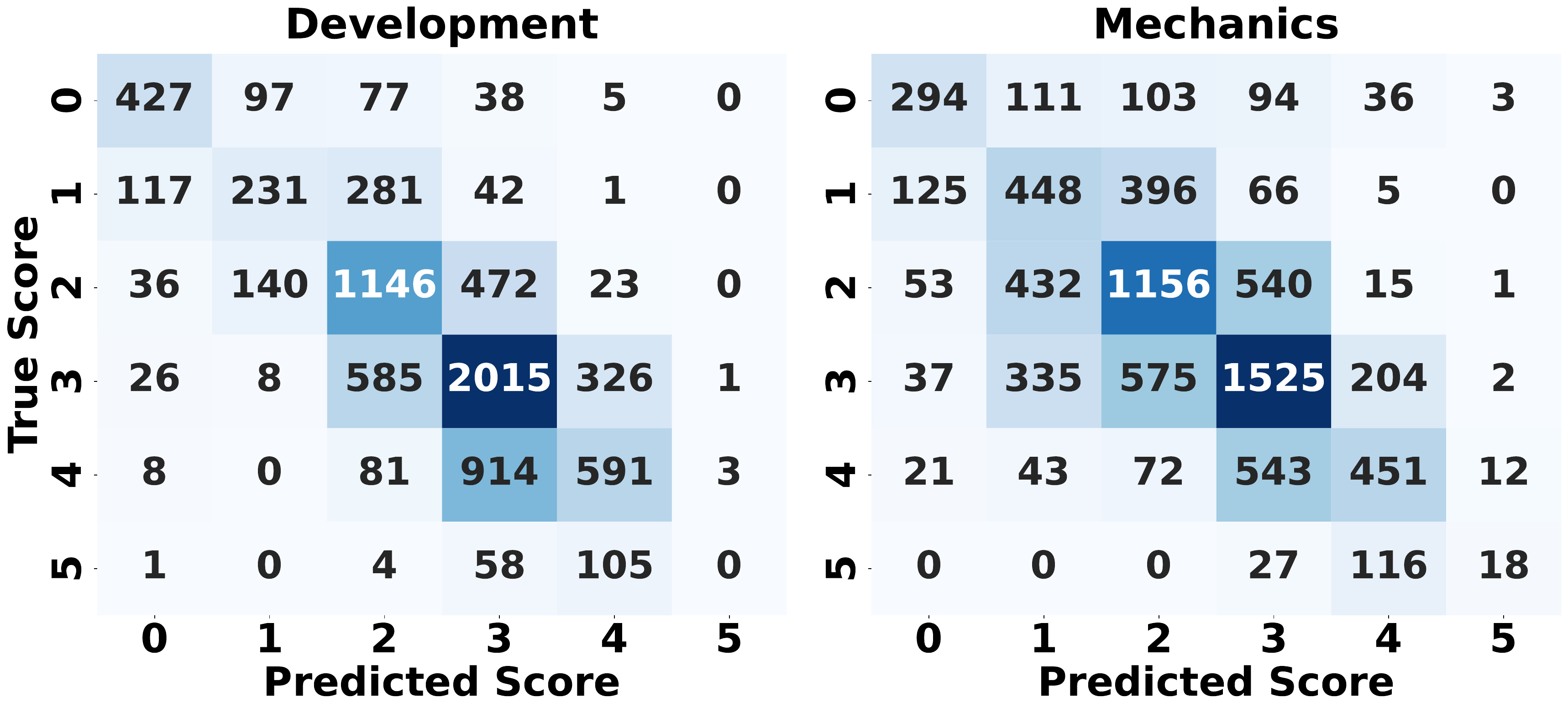}
    \caption{Confusion matrices of \sysname over the 8 test
prompts, covering all 7,859 essays of LAILA.}
\label{fig:cm}
\end{figure}


\paragraph{Failure Analysis}
\label{sec:results-failure}


Figure~\ref{fig:cm} shows that \sysname predicts either the exact human score or an adjacent score for 94.8\% of DEV essays and 88.4\% of MEC essays. Although exact-match accuracy is close to only 50\%, most errors are small, explaining the strong QWK performance. 
The confusion matrices also show a tendency to underpredict the highest score. \sysname assigns a score of 5 to only 4 DEV essays and 36 MEC essays, compared to 168 and 161 in human scores, resulting in mean predictions that are 0.10 and 0.13 points below the human means for DEV and MEC, respectively. 
Even these few predictions of 5 are often wrong: none of the 4 DEV essays and only 18 of the 36 MEC essays actually received a gold score of 5. A possible explanation is the rarity of the maximum score, which appears in about 2\% of essays and therefore provides limited training signal. 

The failure on P8 for MEC has a different pattern. \sysname predicts score 1 for 63.9\% of the essays, although it represents only 7.6\% of the gold labels.
By comparison, Qwen-1.7B$^{\mathrm{SFT}}$ predicts score 1 for 15.5\% of the essays. Since the outputs remain well-formed, the fault lies in the scoring policy rather than in generation. 
One possible explanation is that group-relative optimization made the policy increasingly confident in a particular score during training, reducing score diversity and limiting its ability to generalize to unseen prompts.

\subsection{Feedback Quality (RQ3)}
\label{sec:results-feedback}


\begin{figure*}[t]
\centering
\begin{minipage}[t]{0.49\textwidth}
\centering
\includegraphics[width=\linewidth]{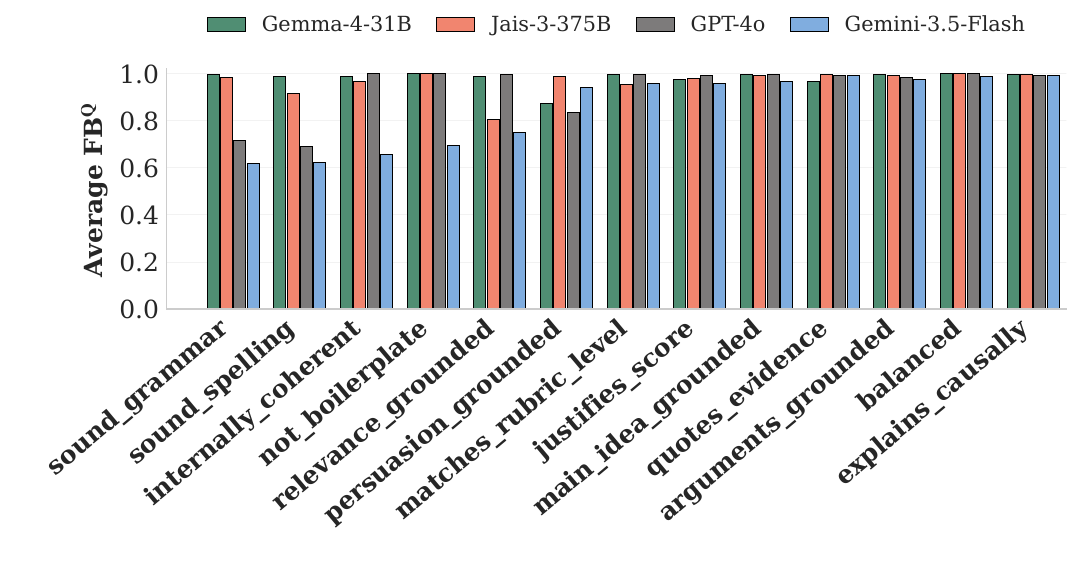}\\[2pt]
\small (a) Development trait
\end{minipage}\hfill
\begin{minipage}[t]{0.49\textwidth}
\centering
\includegraphics[width=\linewidth]{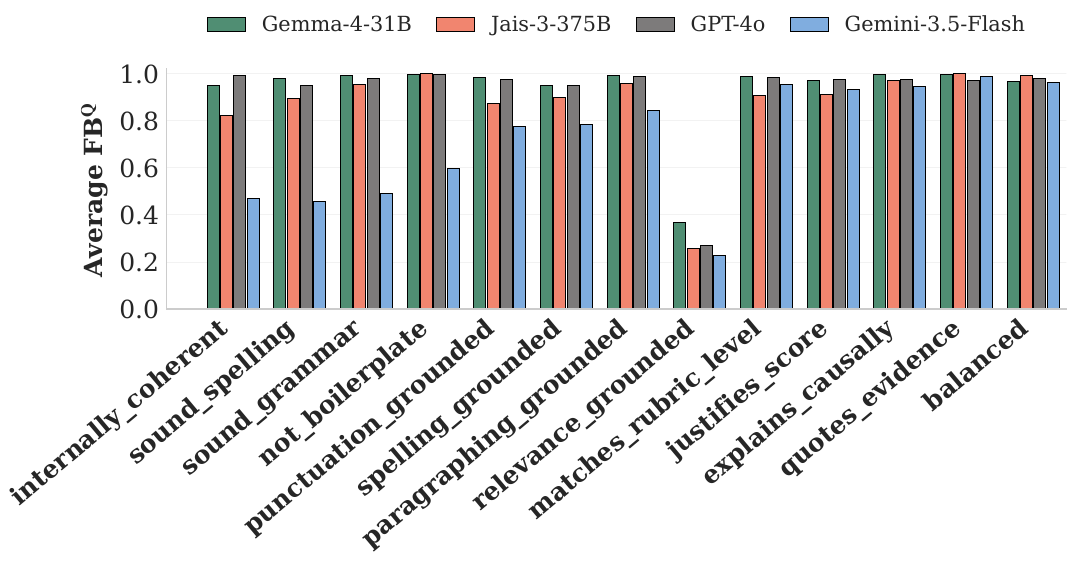}\\[2pt]
\small (b) Mechanics trait
\end{minipage}
\caption{Criterion-level feedback-quality scores from Gemma-31B (the reward judge), Jais-3-375B (the feedback quality judge), and two frontier LLM judges: GPT-4o and Gemini-3.5-Flash, on the 500-feedback test sample.}

\label{fig:feedback-quality}
\end{figure*}

To assess whether Gemma-31B, our reward judge during training, provides reliable feedback-quality reward signals, we conducted an independent evaluation using GPT-4o and Gemini-3.5-Flash, along with Jais-3-375B, which we use to report FB$^Q$. For that, we sampled 500 test responses per trait, balanced across writing prompts. Each judge receives the rubric, prompt, essay, generated feedback, and predicted score, and evaluates the feedback using the same 13-item binary checklist used during training. Checklist scores are normalized to $[0,1]$, and all judges use greedy decoding.

As shown in Figure~\ref{fig:feedback-quality}, Gemma-31B, Jais-3-375B, and GPT-4o assign similarly high overall feedback-quality scores, while Gemini-3.5-Flash is consistently more critical. 
For DEV, the mean scores are 0.982, 0.968, 0.939, and 0.856 for Gemma-31B, Jais-3-375B, GPT-4o, and Gemini-3.5-Flash, respectively; for MEC, the corresponding mean scores are 0.934, 0.881, 0.923, and 0.726.

The largest differences occur in language-related criteria. Across both traits, Gemini assigns lower scores for spelling, grammar, internal coherence, and boilerplate avoidance. 
The other judges do not follow a consistent pattern on these criteria: GPT-4o is also stricter on spelling and grammar for DEV but not for MEC, whereas Jais stays close to Gemma for DEV but is moderately more critical for MEC.
This variation suggests that linguistic-quality criteria are more subjective and judge-dependent, and the lower scores may also reflect the difficulty small LLMs face in producing consistently coherent Arabic feedback. In contrast, the judges agree more strongly on content-grounding criteria, such as essay evidence, causal explanation, score justification, and rubric consistency, indicating that the feedback is generally grounded in the essay and aligned with the score.

For DEV, the rubric-specific criteria receive consistently high scores across judges. 
For MEC, the scores are relatively close across judges,
with Gemini remaining more conservative. However, all four judges assign substantially lower scores to essay-grounded relevance for MEC, which may indicate that the feedback insufficiently addresses topic relevance or that this criterion is less applicable to MEC-focused feedback.

Overall, the external judges broadly support the reward judge’s evaluations on essay grounding, rubric alignment, and score justification, while showing that linguistic quality is more subjective. We provide example outputs in Appendix~\ref{app:feedback-examples}.

\begin{figure*}[h]
\centering
\begin{minipage}[t]{0.47\textwidth}
\centering
\includegraphics[width=\linewidth]{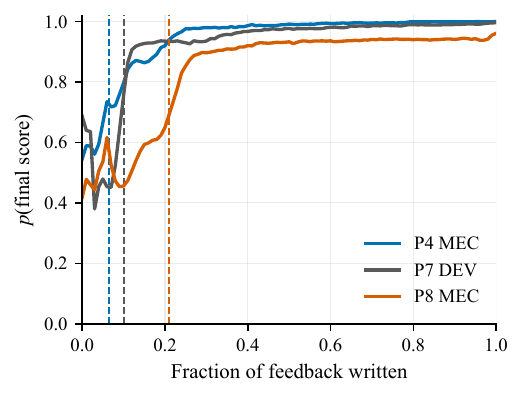}\\[2pt]
\small (a) Commitment point
\end{minipage}\hfill
\begin{minipage}[t]{0.47\textwidth}
\centering
\includegraphics[width=\linewidth]{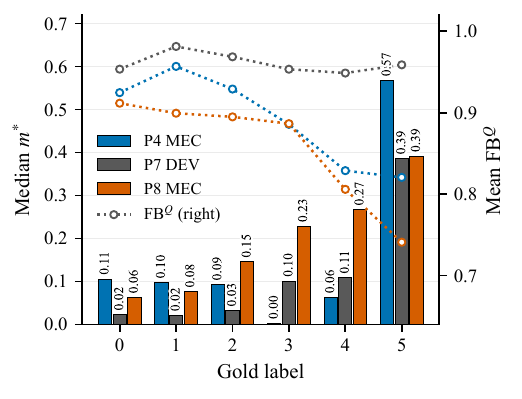}\\[2pt]
\small (b) Commitment by gold label
\end{minipage}
\caption{Early-answering probe on the full test splits of P4 and P8 for
MEC and P7 for DEV. (a)~Mean probability of the finally written score as
the feedback is generated, with dashed lines at each prompt's median
commitment point. (b)~Median commitment point by gold label (bars, left
axis) and mean FB$^Q$ by label (dotted lines, right axis).}
\label{fig:cot}
\end{figure*} 

\subsection{When Is the Score Decided? (RQ4)}
\label{sec:results-cot}

\sysname writes its feedback before its score,
but this order does not reveal when the score is actually decided. 
Since the output is intended as feedback that supports an assessment decision, we examine whether the predicted score is already stable while the feedback is being generated.

To locate the decision point, we adapt the early-answering probe of \citet{lanham2023measuring} to ordinal trait scoring. Given a greedily decoded output of $n$ feedback tokens, we truncate it after its first $c$ tokens, and append the fixed score-field prefix, 
so that the next token to be generated is the score. 
Then, softmax is applied to the logits of the valid score tokens at that step, obtaining a distribution $P_c(s)$ over the score range. Its expectation 
$x_c = \sum_{s=l_t}^{h_t} s\,P_c(s)$ represents the model's expected score if feedback generation stops after $c$ tokens.
We define the commitment point as the earliest position after which the expected score remains within $\delta=0.5$ of the final generated score $\hat{s}$:
\begin{equation}
m^{*} = \frac{1}{n} \min \{c : |x_{c'} - \hat{s}| \le \delta,\;
\forall c' \ge c \}
\label{eq:commit}
\end{equation}
$m^{*}$ therefore measures the fraction of the feedback written before the score is settled. We apply the probe to three test folds: MEC on P4 and P8, where \sysname achieves its largest gain and worst performance, respectively, and DEV on P7. Because $m^{*}$ is strongly right-skewed across essays, with sample skewness between 1.61 and 2.76 across these folds, we report the median commitment point instead of the mean. 

Figure~\ref{fig:cot}(a) shows the mean probability that \sysname assigns to its final generated score as
the feedback is generated. 
On the two strong folds, 
P4 for MEC and P7 for DEV,  the probability is high from the beginning,
with median commitment points of 0.066 on P4 and 0.100 on P7.
Commitment also occurs equally early on correct and incorrect predictions, with a median $m^{*}$ between 0.063 and 0.114 for all error sizes. 
On the other hand, P8 shows a different pattern.
Its median commitment point is approximately 
three times later, at 0.209, and the delay increases with the final prediction error.
Correct predictions have a 
median $m^{*}$ of 0.087, whereas predictions that differ from the gold score by at least two points have a median of 0.225.
Therefore, late commitment on P8 reflects an unstable decision rather than a more careful
assessment. 

Figure~\ref{fig:cot}(b) shows that late commitment concentrates at the top of the score range. For gold labels 0--4, the median $m^{*}$ of the strong folds stays at or below 0.11. 
For essays with a gold score of 5, it rises to 0.567 on P4 and 0.386 on P7, and the model then settles on a lower score, as none of the 2,705 probed essays receives a 5. On P8, the
median $m^{*}$ instead increases steadily with the gold label, from 0.06 at label 0 to 0.39 at label 5. The feedback quality also declines as commitment becomes later.
Mean FB$^Q$ falls from 0.91 at label 0 to 0.74 at label 5 on P8 and from 0.93 to 0.82 on P4, while staying between 0.95 and 0.98 on P7.

Overall, these results indicate that the score is typically decided early during generation, and the feedback presents an explanation of that judgment.


\section{Conclusion} \label{sec:conclusion}
We introduced \sysname, a two-stage framework that trains a small LLM to generate rubric-grounded feedback followed by a trait score for cross-prompt essay scoring. By combining supervised fine-tuning with DAPO, and jointly rewarding score accuracy, feedback quality, and output format, \sysname improves cross-prompt Arabic scoring while producing feedback that is generally grounded in the essay and aligned with the predicted score. External LLM judges broadly support the reliability of the feedback reward, although linguistic-quality judgments remain more judge-dependent. Future work will extend the framework to additional traits, languages, and datasets, and explore human evaluation of the generated feedback.

\section*{Acknowledgments}
This work was made possible by NPRP grant NPRP14S-0402-210127 from the Qatar Research Development and Innovation (QRDI) Council. The work of Sohaila Eltanbouly was also supported by GSRA grant\# GSRA12-L-0413-250111 from QRDI, and the work of Tamer Elsayed was also supported by the awarded research fund QUEX-CENG-GOOGLE-2025-1 from Google. The authors thank Google for providing computing resources for this research through the Spark AI Innovation Hub initiative at Qatar University. The statements made herein are solely the responsibility of the authors.

\section*{Limitations}

This study has several limitations. First, we evaluate \sysname on only two traits from one Arabic AES dataset. Although DEV and MEC represent different scoring settings, further evaluation on additional traits, datasets, and languages is needed to assess generalizability. 

Second, we demonstrate the pipeline using a single student model and a single teacher model. Evaluating other model families and scales would clarify whether the observed improvements depend on the selected models.


Finally, the feedback evaluation relies on LLM judges without human evaluation, and the final 13-item checklist itself has not been independently validated by writing-assessment experts beyond the teacher review of the initial feedback rubric. Although the external judges broadly support the reward judge, their differences on linguistic-quality criteria show that these assessments remain model-dependent. Human evaluation is therefore needed to validate both the checklist criteria and the usefulness of the generated feedback.

\bibliography{custom}

@inproceedings{bashendy-etal-2026-laila,
    title = "{LAILA}: A Large Trait-Based Dataset for {A}rabic Automated Essay Scoring",
    author = "Bashendy, May  and
      Massoud, Walid  and
      Eltanbouly, Sohaila  and
      Albatarni, Salam  and
      Sayed, Marwan  and
      Abir, Abrar  and
      Bouamor, Houda  and
      Elsayed, Tamer",
    editor = "Demberg, Vera  and
      Inui, Kentaro  and
      Marquez, Llu{\'i}s",
    booktitle = "Proceedings of the 19th Conference of the {E}uropean Chapter of the {A}ssociation for {C}omputational {L}inguistics (Volume 1: Long Papers)",
    month = mar,
    year = "2026",
    address = "Rabat, Morocco",
    publisher = "Association for Computational Linguistics",
    url = "https://aclanthology.org/2026.eacl-long.142/",
    doi = "10.18653/v1/2026.eacl-long.142",
    pages = "3074--3091",
    ISBN = "979-8-89176-380-7"
}

@inproceedings{do2024samrl,
    title = "Autoregressive Multi-trait Essay Scoring via Reinforcement Learning with Scoring-aware Multiple Rewards",
    author = "Do, Heejin  and
      Ryu, Sangwon  and
      Lee, Gary",
    editor = "Al-Onaizan, Yaser  and
      Bansal, Mohit  and
      Chen, Yun-Nung",
    booktitle = "Proceedings of the 2024 Conference on Empirical Methods in Natural Language Processing",
    month = nov,
    year = "2024",
    address = "Miami, Florida, USA",
    publisher = "Association for Computational Linguistics",
    url = "https://aclanthology.org/2024.emnlp-main.917/",
    doi = "10.18653/v1/2024.emnlp-main.917",
    pages = "16427--16438"
}

@inproceedings{antoun-etal-2020-arabert,
    title = "{A}ra{BERT}: Transformer-based Model for {A}rabic Language Understanding",
    author = "Antoun, Wissam  and
      Baly, Fady  and
      Hajj, Hazem",
    editor = "Al-Khalifa, Hend  and
      Magdy, Walid  and
      Darwish, Kareem  and
      Elsayed, Tamer  and
      Mubarak, Hamdy",
    booktitle = "Proceedings of the 4th Workshop on Open-Source {A}rabic Corpora and Processing Tools, with a Shared Task on Offensive Language Detection",
    month = may,
    year = "2020",
    address = "Marseille, France",
    publisher = "European Language Resources Association",
    url = "https://aclanthology.org/2020.osact-1.2/",
    pages = "9--15",
    language = "eng",
    ISBN = "979-10-95546-51-1"
}

@inproceedings{eltanbouly-etal-2025-trates,
    title = "{TRATES}: Trait-Specific Rubric-Assisted Cross-Prompt Essay Scoring",
    author = "Eltanbouly, Sohaila  and
      Albatarni, Salam  and
      Elsayed, Tamer",
    editor = "Che, Wanxiang  and
      Nabende, Joyce  and
      Shutova, Ekaterina  and
      Pilehvar, Mohammad Taher",
    booktitle = "Findings of the {A}ssociation for {C}omputational {L}inguistics: {ACL} 2025",
    month = jul,
    year = "2025",
    address = "Vienna, Austria",
    publisher = "Association for Computational Linguistics",
    url = "https://aclanthology.org/2025.findings-acl.1054/",
    doi = "10.18653/v1/2025.findings-acl.1054",
    pages = "20528--20543",
    ISBN = "979-8-89176-256-5"
}

@inproceedings{chen-etal-2025-moose,
    title = "Mixture of Ordered Scoring Experts for Cross-prompt Essay Trait Scoring",
    author = "Chen, Po-Kai  and
      Tsai, Bo-Wei  and
      Wei, Shao Kuan  and
      Wang, Chien-Yao  and
      Wang, Jia-Ching  and
      Huang, Yi-Ting",
    editor = "Che, Wanxiang  and
      Nabende, Joyce  and
      Shutova, Ekaterina  and
      Pilehvar, Mohammad Taher",
    booktitle = "Proceedings of the 63rd Annual Meeting of the {A}ssociation for {C}omputational {L}inguistics (Volume 1: Long Papers)",
    month = jul,
    year = "2025",
    address = "Vienna, Austria",
    publisher = "Association for Computational Linguistics",
    url = "https://aclanthology.org/2025.acl-long.884/",
    doi = "10.18653/v1/2025.acl-long.884",
    pages = "18071--18084",
    ISBN = "979-8-89176-251-0"
}

@inproceedings{elbahnasawi-etal-2026-qayyem,
    title = "Qayyem: A Real-time Platform for Scoring Proficiency of {A}rabic Essays",
    author = "Elbahnasawi, Hoor Tamer  and
      Sayed, Marwan  and
      Eltanbouly, Sohaila  and
      Brahamia, Fatima Zahra  and
      Elsayed, Tamer",
    editor = "Durrett, Greg  and
      Jian, Ping",
    booktitle = "Proceedings of the 64th Annual Meeting of the {A}ssociation for {C}omputational {L}inguistics (Volume 3: System Demonstrations)",
    month = jul,
    year = "2026",
    address = "San Diego, California, United States",
    publisher = "Association for Computational Linguistics",
    url = "https://aclanthology.org/2026.acl-demo.53/",
    doi = "10.18653/v1/2026.acl-demo.53",
    pages = "536--545",
    ISBN = "979-8-89176-392-0"
}

@inproceedings{chu-etal-2025-rationale,
    title = "Rationale Behind Essay Scores: Enhancing {S}-{LLM}{'}s Multi-Trait Essay Scoring with Rationale Generated by {LLM}s",
    author = "Chu, SeongYeub  and
      Kim, Jong Woo  and
      Wong, Bryan  and
      Yi, Mun Yong",
    editor = "Chiruzzo, Luis  and
      Ritter, Alan  and
      Wang, Lu",
    booktitle = "Findings of the {A}ssociation for {C}omputational {L}inguistics: {NAACL} 2025",
    month = apr,
    year = "2025",
    address = "Albuquerque, New Mexico",
    publisher = "Association for Computational Linguistics",
    url = "https://aclanthology.org/2025.findings-naacl.322/",
    doi = "10.18653/v1/2025.findings-naacl.322",
    pages = "5811--5829",
    ISBN = "979-8-89176-195-7"
}

@inproceedings{stahl-etal-2024-exploring,
    title = "Exploring {LLM} Prompting Strategies for Joint Essay Scoring and Feedback Generation",
    author = "Stahl, Maja  and
      Biermann, Leon  and
      Nehring, Andreas  and
      Wachsmuth, Henning",
    editor = {Kochmar, Ekaterina  and
      Bexte, Marie  and
      Burstein, Jill  and
      Horbach, Andrea  and
      Laarmann-Quante, Ronja  and
      Tack, Ana{\"i}s  and
      Yaneva, Victoria  and
      Yuan, Zheng},
    booktitle = "Proceedings of the 19th Workshop on Innovative Use of {NLP} for Building Educational Applications ({BEA} 2024)",
    month = jun,
    year = "2024",
    address = "Mexico City, Mexico",
    publisher = "Association for Computational Linguistics",
    url = "https://aclanthology.org/2024.bea-1.23/",
    pages = "283--298"
}

@inproceedings{li-etal-2023-distilling-chatgpt,
    title = "Distilling {C}hat{GPT} for Explainable Automated Student Answer Assessment",
    author = "Li, Jiazheng  and
      Gui, Lin  and
      Zhou, Yuxiang  and
      West, David  and
      Aloisi, Cesare  and
      He, Yulan",
    editor = "Bouamor, Houda  and
      Pino, Juan  and
      Bali, Kalika",
    booktitle = "Findings of the {A}ssociation for {C}omputational {L}inguistics: {EMNLP} 2023",
    month = dec,
    year = "2023",
    address = "Singapore",
    publisher = "Association for Computational Linguistics",
    url = "https://aclanthology.org/2023.findings-emnlp.399/",
    doi = "10.18653/v1/2023.findings-emnlp.399",
    pages = "6007--6026"
}

@inproceedings{wang-etal-2018-automatic,
    title = "Automatic Essay Scoring Incorporating Rating Schema via Reinforcement Learning",
    author = "Wang, Yucheng  and
      Wei, Zhongyu  and
      Zhou, Yaqian  and
      Huang, Xuanjing",
    editor = "Riloff, Ellen  and
      Chiang, David  and
      Hockenmaier, Julia  and
      Tsujii, Jun{'}ichi",
    booktitle = "Proceedings of the 2018 Conference on Empirical Methods in Natural Language Processing",
    month = oct # "-" # nov,
    year = "2018",
    address = "Brussels, Belgium",
    publisher = "Association for Computational Linguistics",
    url = "https://aclanthology.org/D18-1090/",
    doi = "10.18653/v1/D18-1090",
    pages = "791--797"
}

@inproceedings{li-pan-2025-ceaes,
    title = "{CEAES}: Bidirectional Reinforcement Learning Optimization for Consistent and Explainable Essay Assessment",
    author = "Li, Xia  and
      Pan, Wenjing",
    editor = "Che, Wanxiang  and
      Nabende, Joyce  and
      Shutova, Ekaterina  and
      Pilehvar, Mohammad Taher",
    booktitle = "Proceedings of the 63rd Annual Meeting of the {A}ssociation for {C}omputational {L}inguistics (Volume 1: Long Papers)",
    month = jul,
    year = "2025",
    address = "Vienna, Austria",
    publisher = "Association for Computational Linguistics",
    url = "https://aclanthology.org/2025.acl-long.1273/",
    doi = "10.18653/v1/2025.acl-long.1273",
    pages = "26267--26279",
    ISBN = "979-8-89176-251-0"
}

@inproceedings{albatarni-etal-2026-maple,
    title = "{MAPLE}: A Meta-learning Framework for Cross-Prompt Essay Scoring",
    author = "Albatarni, Salam  and
      Bashendy, May  and
      Eltanbouly, Sohaila  and
      Elsayed, Tamer",
    editor = "Liakata, Maria  and
      Moreira, Viviane P.  and
      Zhang, Jiajun  and
      Jurgens, David",
    booktitle = "Findings of the {A}ssociation for {C}omputational {L}inguistics: {ACL} 2026",
    month = jul,
    year = "2026",
    address = "San Diego, California, United States",
    publisher = "Association for Computational Linguistics",
    url = "https://aclanthology.org/2026.findings-acl.997/",
    doi = "10.18653/v1/2026.findings-acl.997",
    pages = "19948--19961",
    ISBN = "979-8-89176-395-1"
}

@inproceedings{jang-etal-2025-llm,
    title = "{LLM} Agents at the Roundtable: A Multi-Perspective and Dialectical Reasoning Framework for Essay Scoring",
    author = "Jang, Jinhee  and
      Moon, Ayoung  and
      Jung, Minkyoung  and
      Kim, YoungBin  and
      Lee, Seung Jin",
    editor = "Christodoulopoulos, Christos  and
      Chakraborty, Tanmoy  and
      Rose, Carolyn  and
      Peng, Violet",
    booktitle = "Findings of the {A}ssociation for {C}omputational {L}inguistics: {EMNLP} 2025",
    month = nov,
    year = "2025",
    address = "Suzhou, China",
    publisher = "Association for Computational Linguistics",
    url = "https://aclanthology.org/2025.findings-emnlp.1072/",
    doi = "10.18653/v1/2025.findings-emnlp.1072",
    pages = "19674--19687",
    ISBN = "979-8-89176-335-7"
}

@inproceedings{han-etal-2024-llm,
    title = "{LLM}-as-a-tutor in {EFL} Writing Education: Focusing on Evaluation of Student-{LLM} Interaction",
    author = "Han, Jieun  and
      Yoo, Haneul  and
      Myung, Junho  and
      Kim, Minsun  and
      Lim, Hyunseung  and
      Kim, Yoonsu  and
      Lee, Tak Yeon  and
      Hong, Hwajung  and
      Kim, Juho  and
      Ahn, So-Yeon  and
      Oh, Alice",
    editor = "Kumar, Sachin  and
      Balachandran, Vidhisha  and
      Park, Chan Young  and
      Shi, Weijia  and
      Hayati, Shirley Anugrah  and
      Tsvetkov, Yulia  and
      Smith, Noah  and
      Hajishirzi, Hannaneh  and
      Kang, Dongyeop  and
      Jurgens, David",
    booktitle = "Proceedings of the 1st Workshop on Customizable {NLP}: Progress and Challenges in Customizing {NLP} for a Domain, Application, Group, or Individual ({C}ustom{NLP}4{U})",
    month = nov,
    year = "2024",
    address = "Miami, Florida, USA",
    publisher = "Association for Computational Linguistics",
    url = "https://aclanthology.org/2024.customnlp4u-1.21/",
    doi = "10.18653/v1/2024.customnlp4u-1.21",
    pages = "284--293"
}

@inproceedings{xia-etal-2026-psyscore,
    title = "{P}sy{S}core: A Psychometrically-Aware Framework for Trait-Adaptive Essay Scoring and {ZPD}-Scaffolded Feedback",
    author = "Xia, Wei  and
      Wu, Jin  and
      Shi, Haoran  and
      Wang, Xiangyu  and
      Zheng, Chanjin",
    editor = "Liakata, Maria  and
      Moreira, Viviane P.  and
      Zhang, Jiajun  and
      Jurgens, David",
    booktitle = "Findings of the {A}ssociation for {C}omputational {L}inguistics: {ACL} 2026",
    month = jul,
    year = "2026",
    address = "San Diego, California, United States",
    publisher = "Association for Computational Linguistics",
    url = "https://aclanthology.org/2026.findings-acl.384/",
    doi = "10.18653/v1/2026.findings-acl.384",
    pages = "7768--7786",
    ISBN = "979-8-89176-395-1"
}

@inproceedings{chu-etal-2026-feedeval,
    title = "{F}eed{E}val: Pedagogically Aligned Evaluation of {LLM}-Generated Essay Feedback",
    author = "Chu, SeongYeub  and
      Kim, Jongwoo  and
      Yi, Mun Yong",
    editor = "Liakata, Maria  and
      Moreira, Viviane P.  and
      Zhang, Jiajun  and
      Jurgens, David",
    booktitle = "Findings of the {A}ssociation for {C}omputational {L}inguistics: {ACL} 2026",
    month = jul,
    year = "2026",
    address = "San Diego, California, United States",
    publisher = "Association for Computational Linguistics",
    url = "https://aclanthology.org/2026.findings-acl.615/",
    doi = "10.18653/v1/2026.findings-acl.615",
    pages = "12648--12674",
    ISBN = "979-8-89176-395-1"
}

@misc{ifm2026jais3,
    title = "{Jais 3}: Introducing {Arabic}-centric Agentic {AI}",
    author = "{Team IFM} and Haonan Li and Hadi Abdine and Nikhil Ranjan and Mohamed Anwar and Ahmad Chamma and Amr Mohamed and Ahmed Frikha and Dani Bouch and Maaz Maqsood and George Ibrahim and Mostafa Awad and Nurkhan Laiyk and Hasan Iqbal and Abhishek Maiti and Bilal Bouardi and Shivam Chauhan and Ahmer Tabassum and Owais Aijaz and Omar Arbi and Neha Sengupta and Aaryamonvikram Singh and Abdelhakim Freihat and Sarath Chandran and Rahul Pal and Mohammed Bellam and Sajid Siddiki and Sarah AlBarri and Debopriyo Banerjee and Ali El Filali and Samta Kamboj and Rifo Genadi and Ahmed Attia and Go Inoue and Shuonan Dong and Amine Khelif Khelif and Evan Dufraisse and Florian Valade and Tapas Sen and Guowei He and Sunil Sahu and Onkar Pandit and Kareem Magdy and Sheikh Khalid bin Khalifa Al Nahyan and Samujjwal Ghosh and Zainul Abedien Ahmed Quraishi and Larry Murray and Avraham Sheinin and Natalia Vassilieva and Preslav Nakov and Guokan Shang and Xuguang Hector Ren and Zhengzhong Liu and Eric Xing",
    year = "2026",
    eprint = "2611.10224",
    archivePrefix = "arXiv",
    primaryClass = "cs.CL",
    url = "https://arxiv.org/abs/2611.10224"
}

@article{misgna2026leafpp,
    title = "{LEAF++}: Trait-Annotated Essay Feedback Dataset With Validation of Trait Scores via {LLMs}",
    author = "Misgna, Haile and On, Byung-Won and Lee, Ingyu and Choi, Gyu Sang",
    journal = "IEEE Access",
    volume = "14",
    pages = "9062--9082",
    year = "2026",
    doi = "10.1109/ACCESS.2025.3646052",
    url = "https://doi.org/10.1109/ACCESS.2025.3646052"
}

@misc{shao2024deepseekmath,
    title = "{DeepSeekMath}: Pushing the Limits of Mathematical Reasoning in Open Language Models",
    author = "Zhihong Shao and Peiyi Wang and Qihao Zhu and Runxin Xu and Junxiao Song and Xiao Bi and Haowei Zhang and Mingchuan Zhang and Y. K. Li and Y. Wu and Daya Guo",
    year = "2024",
    eprint = "2402.03300",
    archivePrefix = "arXiv",
    primaryClass = "cs.CL",
    url = "https://arxiv.org/abs/2402.03300"
}

@inproceedings{yu2025dapo,
    author = {Yu, Qiying and Zhang, Zheng and Zhu, Ruofei and Yuan, Yufeng and Zuo, Xiaochen and Yue, Yu and Dai, Weinan and Fan, Tiantian and Liu, Gaohong and Liu, Juncai and Liu, Lingjun and Liu, Xin and Lin, Haibin and Lin, Zhiqi and Ma, Bole and Sheng, Guangming and Tong, Yuxuan and Zhang, Chi and Zhang, Mofan and Zhang, Ru and Zhang, Wang and Zhu, Hang and Zhu, Jinhua and Chen, Jiaze and Chen, Jiangjie and Wang, Chengyi and Yu, Hongli and Song, Yuxuan and Wei, Xiangpeng and Zhou, Hao and Liu, Jingjing and Ma, Wei-Ying and Zhang, Ya-Qin and Yan, Lin and Wu, Yonghui and Wang, Mingxuan},
    booktitle = {Advances in Neural Information Processing Systems},
    doi = {10.52202/085713-3775},
    editor = {D. Belgrave and C. Zhang and H. Lin and R. Pascanu and P. Koniusz and M. Ghassemi and N. Chen},
    pages = {113222--113244},
    publisher = {Curran Associates, Inc.},
    title = {{DAPO}: An Open-Source {LLM} Reinforcement Learning System at Scale},
    url = {https://proceedings.neurips.cc/paper_files/paper/2025/file/a4277440d50f1f15d2cb4c14f7e0c0d2-Paper-Conference.pdf},
    volume = {38},
    year = {2025}
}

@misc{qwen3,
    title = "{Qwen3} Technical Report",
    author = "An Yang and Anfeng Li and Baosong Yang and Beichen Zhang and Binyuan Hui and Bo Zheng and Bowen Yu and Chang Gao and Chengen Huang and Chenxu Lv and Chujie Zheng and Dayiheng Liu and Fan Zhou and Fei Huang and Feng Hu and Hao Ge and Haoran Wei and Huan Lin and Jialong Tang and Jian Yang and Jianhong Tu and Jianwei Zhang and Jianxin Yang and Jiaxi Yang and Jing Zhou and Jingren Zhou and Junyang Lin and Kai Dang and Keqin Bao and Kexin Yang and Le Yu and Lianghao Deng and Mei Li and Mingfeng Xue and Mingze Li and Pei Zhang and Peng Wang and Qin Zhu and Rui Men and Ruize Gao and Shixuan Liu and Shuang Luo and Tianhao Li and Tianyi Tang and Wenbiao Yin and Xingzhang Ren and Xinyu Wang and Xinyu Zhang and Xuancheng Ren and Yang Fan and Yang Su and Yichang Zhang and Yinger Zhang and Yu Wan and Yuqiong Liu and Zekun Wang and Zeyu Cui and Zhenru Zhang and Zhipeng Zhou and Zihan Qiu",
    year = "2025",
    eprint = "2505.09388",
    archivePrefix = "arXiv",
    primaryClass = "cs.CL",
    url = "https://arxiv.org/abs/2505.09388"
}

@inproceedings{zelikman2022star,
    author = {Zelikman, Eric and Wu, Yuhuai and Mu, Jesse and Goodman, Noah},
    booktitle = {Advances in Neural Information Processing Systems},
    doi = {10.52202/068431-1126},
    editor = {S. Koyejo and S. Mohamed and A. Agarwal and D. Belgrave and K. Cho and A. Oh},
    pages = {15476--15488},
    publisher = {Curran Associates, Inc.},
    title = {{STaR}: Bootstrapping Reasoning With Reasoning},
    url = {https://proceedings.neurips.cc/paper_files/paper/2022/file/639a9a172c044fbb64175b5fad42e9a5-Paper-Conference.pdf},
    volume = {35},
    year = {2022}
}

@article{guo2025deepseekr1,
    title = "{DeepSeek-R1} incentivizes reasoning in {LLMs} through reinforcement learning",
    author = "Guo, Daya and Yang, Dejian and Zhang, Haowei and Song, Junxiao and Wang, Peiyi and Zhu, Qihao and Xu, Runxin and Zhang, Ruoyu and Ma, Shirong and Bi, Xiao and Zhang, Xiaokang and Yu, Xingkai and Wu, Yu and Wu, Z. F. and Gou, Zhibin and Shao, Zhihong and Li, Zhuoshu and Gao, Ziyi and Liu, Aixin and Xue, Bing and Wang, Bingxuan and Wu, Bochao and Feng, Bei and Lu, Chengda and Zhao, Chenggang and Deng, Chengqi and Ruan, Chong and Dai, Damai and Chen, Deli and Ji, Dongjie and Li, Erhang and Lin, Fangyun and Dai, Fucong and Luo, Fuli and Hao, Guangbo and Chen, Guanting and Li, Guowei and Zhang, H. and Xu, Hanwei and Ding, Honghui and Gao, Huazuo and Qu, Hui and Li, Hui and Guo, Jianzhong and Li, Jiashi and Chen, Jingchang and Yuan, Jingyang and Tu, Jinhao and Qiu, Junjie and Li, Junlong and Cai, J. L. and Ni, Jiaqi and Liang, Jian and Chen, Jin and Dong, Kai and Hu, Kai and You, Kaichao and Gao, Kaige and Guan, Kang and Huang, Kexin and Yu, Kuai and Wang, Lean and Zhang, Lecong and Zhao, Liang and Wang, Litong and Zhang, Liyue and Xu, Lei and Xia, Leyi and Zhang, Mingchuan and Zhang, Minghua and Tang, Minghui and Zhou, Mingxu and Li, Meng and Wang, Miaojun and Li, Mingming and Tian, Ning and Huang, Panpan and Zhang, Peng and Wang, Qiancheng and Chen, Qinyu and Du, Qiushi and Ge, Ruiqi and Zhang, Ruisong and Pan, Ruizhe and Wang, Runji and Chen, R. J. and Jin, R. L. and Chen, Ruyi and Lu, Shanghao and Zhou, Shangyan and Chen, Shanhuang and Ye, Shengfeng and Wang, Shiyu and Yu, Shuiping and Zhou, Shunfeng and Pan, Shuting and Li, S. S. and Zhou, Shuang and Wu, Shaoqing and Yun, Tao and Pei, Tian and Sun, Tianyu and Wang, T. and Zeng, Wangding and Liu, Wen and Liang, Wenfeng and Gao, Wenjun and Yu, Wenqin and Zhang, Wentao and Xiao, W. L. and An, Wei and Liu, Xiaodong and Wang, Xiaohan and Chen, Xiaokang and Nie, Xiaotao and Cheng, Xin and Liu, Xin and Xie, Xin and Liu, Xingchao and Yang, Xinyu and Li, Xinyuan and Su, Xuecheng and Lin, Xuheng and Li, X. Q. and Jin, Xiangyue and Shen, Xiaojin and Chen, Xiaosha and Sun, Xiaowen and Wang, Xiaoxiang and Song, Xinnan and Zhou, Xinyi and Wang, Xianzu and Shan, Xinxia and Li, Y. K. and Wang, Y. Q. and Wei, Y. X. and Zhang, Yang and Xu, Yanhong and Li, Yao and Zhao, Yao and Sun, Yaofeng and Wang, Yaohui and Yu, Yi and Zhang, Yichao and Shi, Yifan and Xiong, Yiliang and He, Ying and Piao, Yishi and Wang, Yisong and Tan, Yixuan and Ma, Yiyang and Liu, Yiyuan and Guo, Yongqiang and Ou, Yuan and Wang, Yuduan and Gong, Yue and Zou, Yuheng and He, Yujia and Xiong, Yunfan and Luo, Yuxiang and You, Yuxiang and Liu, Yuxuan and Zhou, Yuyang and Zhu, Y. X. and Huang, Yanping and Li, Yaohui and Zheng, Yi and Zhu, Yuchen and Ma, Yunxian and Tang, Ying and Zha, Yukun and Yan, Yuting and Ren, Z. Z. and Ren, Zehui and Sha, Zhangli and Fu, Zhe and Xu, Zhean and Xie, Zhenda and Zhang, Zhengyan and Hao, Zhewen and Ma, Zhicheng and Yan, Zhigang and Wu, Zhiyu and Gu, Zihui and Zhu, Zijia and Liu, Zijun and Li, Zilin and Xie, Ziwei and Song, Ziyang and Pan, Zizheng and Huang, Zhen and Xu, Zhipeng and Zhang, Zhongyu and Zhang, Zhen",
    journal = "Nature",
    volume = "645",
    number = "8081",
    pages = "633--638",
    month = sep,
    year = "2025",
    doi = "10.1038/s41586-025-09422-z",
    url = "https://doi.org/10.1038/s41586-025-09422-z"
}

@inproceedings{ouyang2022instructgpt,
    author = {Ouyang, Long and Wu, Jeffrey and Jiang, Xu and Almeida, Diogo and Wainwright, Carroll and Mishkin, Pamela and Zhang, Chong and Agarwal, Sandhini and Slama, Katarina and Ray, Alex and Schulman, John and Hilton, Jacob and Kelton, Fraser and Miller, Luke and Simens, Maddie and Askell, Amanda and Welinder, Peter and Christiano, Paul F and Leike, Jan and Lowe, Ryan},
    booktitle = {Advances in Neural Information Processing Systems},
    doi = {10.52202/068431-2011},
    editor = {S. Koyejo and S. Mohamed and A. Agarwal and D. Belgrave and K. Cho and A. Oh},
    pages = {27730--27744},
    publisher = {Curran Associates, Inc.},
    title = {Training language models to follow instructions with human feedback},
    url = {https://proceedings.neurips.cc/paper_files/paper/2022/file/b1efde53be364a73914f58805a001731-Paper-Conference.pdf},
    volume = {35},
    year = {2022}
}

@misc{lanham2023measuring,
    title = "Measuring Faithfulness in Chain-of-Thought Reasoning",
    author = "Tamera Lanham and Anna Chen and Ansh Radhakrishnan and Benoit Steiner and Carson Denison and Danny Hernandez and Dustin Li and Esin Durmus and Evan Hubinger and Jackson Kernion and Kamil{\.e} Luko{\v{s}}i{\=u}t{\.e} and Karina Nguyen and Newton Cheng and Nicholas Joseph and Nicholas Schiefer and Oliver Rausch and Robin Larson and Sam McCandlish and Sandipan Kundu and Saurav Kadavath and Shannon Yang and Thomas Henighan and Timothy Maxwell and Timothy Telleen-Lawton and Tristan Hume and Zac Hatfield-Dodds and Jared Kaplan and Jan Brauner and Samuel R. Bowman and Ethan Perez",
    year = "2023",
    eprint = "2307.13702",
    archivePrefix = "arXiv",
    primaryClass = "cs.AI",
    url = "https://arxiv.org/abs/2307.13702"
}

@misc{gemma2026gemma4,
    title = "{Gemma 4} Technical Report",
    author = "{Gemma Team}",
    year = "2026",
    eprint = "2607.02770",
    archivePrefix = "arXiv",
    primaryClass = "cs.CL",
    url = "https://arxiv.org/abs/2607.02770"
}

@article{cohen1968weighted,
    title = "Weighted kappa: Nominal scale agreement provision for scaled disagreement or partial credit",
    author = "Cohen, Jacob",
    journal = "Psychological Bulletin",
    volume = "70",
    number = "4",
    pages = "213--220",
    year = "1968",
    doi = "10.1037/h0026256",
    url = "https://doi.org/10.1037/h0026256"
}

@article{teach2Reason,
    title = "Teach-to-Reason with Scoring: Self-Explainable Rationale-Driven Multi-Trait Essay Scoring",
    author = "Do, Heejin and Ryu, Sangwon and Lee, Gary Geunbae",
    journal = "Expert Systems with Applications",
    volume = "319",
    pages = "132119",
    month = jul,
    year = "2026",
    doi = "10.1016/j.eswa.2026.132119",
    url = "https://doi.org/10.1016/j.eswa.2026.132119"
}

@inproceedings{gunjal2026rubrics,
    title = "Rubrics as Rewards: Reinforcement Learning Beyond Verifiable Domains",
    author = "Anisha Gunjal and Anthony Wang and Elaine Lau and Vaskar Nath and Yunzhong He and Bing Liu and Sean M. Hendryx",
    booktitle = "The Fourteenth International Conference on Learning Representations",
    year = "2026",
    url = "https://openreview.net/forum?id=c1bTcrDmt4"
}

@inproceedings{viswanathan2026checklists,
    author = {Viswanathan, Vijay and Sun, Yanchao and Kong, Xiang and Cao, Meng and Neubig, Graham and Wu, Sherry},
    booktitle = {Advances in Neural Information Processing Systems},
    doi = {10.52202/085713-3824},
    editor = {D. Belgrave and C. Zhang and H. Lin and R. Pascanu and P. Koniusz and M. Ghassemi and N. Chen},
    pages = {114728--114754},
    publisher = {Curran Associates, Inc.},
    title = {Checklists Are Better Than Reward Models For Aligning Language Models},
    url = {https://proceedings.neurips.cc/paper_files/paper/2025/file/a6837c1dd021f76f1b4098e3722052a8-Paper-Conference.pdf},
    volume = {38},
    year = {2025}
}

\appendix

\section{Prompt Templates}
\label{app:prompt-templates}

Figures~\ref{fig:main_prompt}--\ref{fig:judge-prompt} present the prompts used across the training and feedback-evaluation stages. The LLM prompt in Figure~\ref{fig:main_prompt} is used by Qwen-1.7B during the SFT and RL stages. To generate the SFT demonstrations, Gemma-31B receives the same prompt with the gold-score conditioning block in Figure~\ref{fig:gold-demo-prompt} appended to the user message. During RL, Gemma-31B evaluates the generated feedback using the checklist-based judge prompt in Figure~\ref{fig:judge-prompt}. The same prompt is later used with Jais-3-375B to compute FB$^Q$ and with GPT-4o and Gemini-3.5-Flash for the independent judge validation. All prompts were originally written and used in Arabic. We provide English translations here for readability, while the original Arabic prompts will be released with the code.

\begin{figure*}[ht!]
    \centering
    \begin{minipage}{\linewidth}
        \begin{tcolorbox}[colback=gray!5, colframe=black, boxrule=0.5pt, left=2pt, right=2pt, top=2pt, bottom=2pt]
{\fontsize{10}{10}\selectfont

\textbf{$[$System Message]} \\
You are a specialist evaluator of Arabic essays. Your task is to evaluate the
<\textcolor{blue}{trait\_name}> of the following essay according to the scoring rubric.

Evaluation trait: <\textcolor{blue}{trait\_name}> \\
Score range: 0--5 \\
Scoring rubric: <\textcolor{blue}{trait\_rubric}> \\

Follow these instructions in order: \\
1. Inside the <reasoning> tag, write a structured justification with two parts: \\
   - Strengths: aspects of the essay that justify the assigned score. \\
   - Weaknesses: gaps that prevented the essay from receiving a higher score.\\
2. After the analysis, provide the final score as an integer within the
   specified range.\\

Format your response as follows: \\
<reasoning> \\
Strengths: \\
$[$Aspects that justify the assigned score] \\
Weaknesses: \\
$[$Gaps that prevented the essay from receiving a higher score] \\
</reasoning> \\
<answer> <\textcolor{blue}{trait\_name}>: X </answer> \\

Replace X with the score only. The trait name must remain exactly
"<\textcolor{blue}{trait\_name}>", followed by a colon and the score. \\

\textbf{$[$User Message]} \\
You are a specialist essay evaluator. Your task is to score the following
essay after reading the assigned writing prompt.

Writing prompt:
<\textcolor{blue}{prompt\_text}>

Student essay:
<\textcolor{blue}{essay\_text}> 

After reading the assigned writing prompt and the student essay, write a
structured justification inside <reasoning> in two parts: first, the strengths
that justify the assigned score, and then the weaknesses that prevented the
essay from receiving a higher score. Then write only the final score inside
<answer>, using the required format.

}
\end{tcolorbox}        
        \captionof{figure}{The LLM prompt used by Gemma-31B, together with the gold-score conditioning block in Figure~\ref{fig:gold-demo-prompt}, to generate SFT demonstrations, and by Qwen-1.7B during the SFT and RL stages. Blue text indicates components for the target trait.}
\label{fig:main_prompt}

    \end{minipage}
\end{figure*}


\begin{figure*}[ht!]
    \centering
    \begin{minipage}{\linewidth}
        \begin{tcolorbox}[colback=gray!5, colframe=black, boxrule=0.5pt, left=2pt, right=2pt, top=2pt, bottom=2pt]
{\fontsize{10}{10}\selectfont

Important note: the official correct score for this essay is:

- <\textcolor{blue}{trait\_name}>: <\textcolor{blue}{gold\_score}>

Your task is not to propose a new score, but to write a justification that
explains this exact official score. Inside <reasoning>, describe the strengths
that justify the assigned score and the weaknesses that prevented the essay
from receiving a higher score, citing specific evidence from the student's
essay. Do not state that the score was provided to you in advance.

End your response with exactly the following line: \\
<answer> <\textcolor{blue}{trait\_name}>: <\textcolor{blue}{gold\_score}> </answer>

}
\end{tcolorbox}
        \captionof{figure}{Gold-score conditioning block appended to the base prompt in Figure~\ref{fig:main_prompt} when Gemma-31B generates the gold SFT demonstrations. Blue text indicates example-specific inputs.}
\label{fig:gold-demo-prompt}
    \end{minipage}
\end{figure*}


\begin{figure*}[ht!]
    \centering
    \begin{minipage}{\linewidth}
        \begin{tcolorbox}[colback=gray!5, colframe=black, boxrule=0.5pt, left=2pt, right=2pt, top=2pt, bottom=2pt]
{\fontsize{10}{10}\selectfont

\textbf{$[$System Message]}

You are an expert language supervisor. Your task is to evaluate the quality of feedback written by an automated model to justify the score it assigned to an essay for the <\textcolor{blue}{trait\_name}> trait. Read the scoring rubric, essay, and feedback, and evaluate only the feedback. \\

Assign 1 if a criterion is satisfied and 0 otherwise. Apply a strict standard:
assign 1 only when the criterion is clearly satisfied and supported by the
essay; otherwise, assign 0. \\

Return only a JSON object with the following keys: \\
\{"relevance\_grounded":0/1, 
 "<\textcolor{blue}{trait-specific criterion}>":0/1,
 "<\textcolor{blue}{trait-specific criterion}>":0/1,
 "<\textcolor{blue}{trait-specific criterion}>":0/1,
 "quotes\_evidence":0/1,
 "explains\_causally":0/1,
 "balanced":0/1,
 "matches\_rubric\_level":0/1,
 "justifies\_score":0/1,
 "not\_boilerplate":0/1,
 "sound\_spelling":0/1,
 "sound\_grammar":0/1,
 "internally\_coherent":0/1\} \\

For each of the first four criteria, the judgment must be supported by a specific detail from the essay; otherwise, assign 0. \\

Criterion descriptions: <\textcolor{blue}{criteria keys with their descriptions}> \\

\textbf{$[$User Message]}

Evaluate the quality of the following feedback generated by an LLM, using the
information below. \\

Trait scoring rubric: \\
<scoring\_rubric> \\
Trait name: <\textcolor{blue}{trait\_name}> \\
Scoring rubric: \\
<\textcolor{blue}{trait\_rubric}> \\
</scoring\_rubric> \\

Writing prompt assigned to the student: \\
<writing\_prompt> \\
<\textcolor{blue}{prompt\_text}> \\
</writing\_prompt> \\

Essay written by the student: \\
<student\_essay> \\
<\textcolor{blue}{essay\_text}> \\
</student\_essay> \\

The feedback to be evaluated, containing the justification inside <reasoning> and the score inside <answer>: \\
<model\_feedback> \\
<\textcolor{blue}{model\_response}> \\
</model\_feedback> \\

Return only a JSON object containing the 13 required keys, with each value
equal to 0 or 1, and no additional text.

}
\end{tcolorbox}
        \captionof{figure}{The checklist-based prompt used by Gemma-31B as the feedback reward judge during RL. The same prompt is used with Jais-3-375B to compute FB$^Q$ and with GPT-4o and Gemini-3.5-Flash for the independent judge validation. Blue text indicates trait- and example-specific inputs. The criteria description is provided in Table~\ref{tab:checklist}.}
\label{fig:judge-prompt}
    \end{minipage}
\end{figure*}


\section{Background} 
\label{app:background}
RL can be used to optimize an LLM directly using task-specific rewards. The Group Relative Policy Optimization (GRPO) is a widely used RL algorithm that optimizes an LLM using groups of outputs sampled for the same input \citep{shao2024deepseekmath}. It estimates the advantage of each output relative to the rewards of the other outputs in its group.

DAPO extends GRPO with several changes designed to improve the stability and effectiveness of group-based RL training \citep{yu2025dapo}. Given an input $x$, DAPO samples a group of $G$ outputs $\{o_i\}_{i=1}^{G}$ from the old policy $\pi_{\theta_{\mathrm{old}}}$.
Each output receives a reward $R_i$, which is normalized using the rewards of the group to obtain the group-relative advantage $\hat{A}_i$. DAPO then optimizes the following objective:

\begin{equation}
\begin{aligned}
\mathcal{J}(\theta) 
={}&
\mathbb{E}_{x,\,\{o_i\}_{i=1}^{G}
\sim \pi_{\theta_{\mathrm{old}}}}
\Bigg[
\frac{1}{\sum_{i=1}^{G}|o_i|}
\sum_{i=1}^{G}\sum_{t=1}^{|o_i|} \\
&\qquad\qquad \min\Big(
\rho_{i,t}(\theta)\hat{A}_i,
\operatorname{clip}( 
\rho_{i,t}(\theta), \\ 
&\qquad\qquad
1-\varepsilon_{\mathrm{low}},
1+\varepsilon_{\mathrm{high}}
)\hat{A}_i
\Big)
\Bigg]
\end{aligned}
\label{eq:dapo}
\end{equation}

where $|o_i|$ is the number of tokens in output $o_i$, while $\varepsilon_{\mathrm{low}}$ and $\varepsilon_{\mathrm{high}}$ are the lower and upper clipping bounds, respectively. 
The importance ratio $\rho_{i,t}(\theta)$ measures the change in the probability assigned to token $o_{i,t}$ under the updated policy relative to the old policy:  
\begin{equation}
\rho_{i,t}(\theta)
=
\frac{
\pi_{\theta}\!\left(o_{i,t}\mid x,o_{i,<t}\right)
}{
\pi_{\theta_{\mathrm{old}}}\!\left(o_{i,t}\mid x,o_{i,<t}\right)
}.
\label{eq:importance_ratio}
\end{equation}

DAPO normalizes the loss by the total number of generated tokens. As a result, each token contributes equally to the objective regardless of the length of the output in which it appears. DAPO also uses separate lower and upper clipping bounds to control how much token probabilities can decrease or increase during an update. A larger upper bound allows the policy to increase the probabilities of useful low-probability tokens more strongly, which encourages exploration while limiting unstable policy changes.

DAPO further uses dynamic sampling to ensure that the sampled groups provide a useful learning signal. Groups with no reward variation produce zero group-relative advantages and therefore do not contribute to learning. Such groups are discarded and resampled until the batch contains groups with sufficient reward variation.

Finally, DAPO applies overlong reward shaping to reduce the effect of truncated outputs. Rather than assigning an abrupt penalty only when an output reaches the maximum generation length, it gradually penalizes outputs as they approach this limit. This provides an early signal that encourages the model to complete its response within the allowed length while avoiding excessive penalties for otherwise useful long outputs.

\section{Feedback Quality Checklist} \label{app:checklist}
The feedback quality reward is computed using a checklist of 13 binary criteria organized into two groups: four \emph{rubric-specific} criteria and nine \emph{trait-generic} criteria. The rubric-specific criteria evaluate whether the feedback addresses the writing aspects of the target trait and grounds each judgment in a concrete detail from the essay.

The relevance criterion is shared across traits and checks whether the feedback assesses how well the essay addresses the assigned topic using specific essay evidence. This criterion reflects LAILA scoring scheme, in which an off-topic essay receives a score of 0 for all traits.
The remaining three criteria depend on the target trait. For DEV, they assess the main idea, arguments and supporting evidence, and persuasive techniques. For Mechanics, they assess spelling, punctuation, and paragraphing and presentation.

The nine trait-generic criteria are shared across traits and evaluate the overall quality of the feedback. They assess whether the feedback uses essay evidence, explains its judgments, balances strengths and weaknesses, aligns with and justifies the assigned score, avoids boilerplate, and is linguistically sound and internally coherent. Table~\ref{tab:checklist} presents the full checklist.

\begin{table*}[h]
\centering
\small
\begin{tblr}{
  width = \linewidth,
  rowsep = 1.5pt,
  colspec = {Q[c,m,wd=0.05\linewidth]
             Q[l,m,wd=0.19\linewidth]
             Q[c,m,wd=0.08\linewidth]
             X[l,m]},
  cell{1}{2} = {font=\bfseries},
  cell{1}{3} = {font=\bfseries},
  cell{1}{4} = {font=\bfseries},
  cell{2}{1} = {r=7}{c},
  cell{3}{3} = {r=3}{},
  cell{6}{3} = {r=3}{},
  cell{9}{1} = {r=9}{},
  cell{9}{3} = {r=9}{},
  hline{1-2,9,18} = {-}{},
  hline{3,6} = {2-4}{},
}
 & Item & Trait & Description\\
\begin{sideways}rubric-specific\end{sideways} & relevance\_grounded~ & Both & The feedback assesses whether the essay addresses the assigned topic and supports that assessment
  with a specific example from the essay.\\
 & main\_idea\_grounded & DEV & Assesses the clarity of the main idea and identifies essay evidence showing its presence or absence.\\
 & arguments\_grounded &  & Evaluates the essay’s arguments and evidence, specifying what is actually present and what is
  missing.\\
 & persuasion\_grounded &  & Evaluates persuasive techniques, citing examples from the essay or explicitly noting their
  absence.\\
 & spelling\_grounded & MEC & Assesses spelling by identifying and correcting a specific misspelled word, or explicitly stating that no spelling errors occur.\\
 & punctuation\_grounded &  & Assesses punctuation using a specific location where punctuation was used correctly or incorrectly, rather than making a general claim.\\
 & paragraphing\_grounded &  & Assesses paragraphing and overall presentation by describing the essay’s actual organization\\
\begin{sideways}trait-generic\end{sideways} & quotes\_evidence & Both & Quotes or specifically paraphrases material from the student essay, rather than from the writing prompt or scoring rubric.\\
 & explains\_causally &  & Connects each evaluation to evidence and explains why it supports the evaluation, rather than merely listing general labels.\\
 & balanced &  & Discusses strengths and weaknesses in a way appropriate to the essay’s quality, rather than providing only generic criticism.\\
 & matches\_rubric\_level~ &  & The feedback is consistent with the rubric description associated with the score assigned by the grading model.\\
 & justifies\_score &  & Explains why the essay deserves the particular assigned score rather than another score.\\
 & not\_boilerplate &  & Is sufficiently essay-specific and could not simply be reused for any essay responding to the same prompt.\\
 & sound\_spelling &  & The feedback itself has correct spelling and punctuation and contains no obvious errors.\\
 & sound\_grammar &  & The feedback itself uses grammatically and syntactically correct, clearly constructed sentences.\\
 & internally\_coherent &  & The feedback is logically connected and non-contradictory; it does not both affirm and deny the same quality, and its reasoning leads coherently to the score.
\end{tblr}

\caption{The rubric-specific and trait-generic checklist criteria used to evaluate the generated feedback.}
\label{tab:checklist}
\end{table*}

\begin{figure*}[htp]
    \centering
    \begin{minipage}{\linewidth}
        \begin{tcolorbox}[colback=gray!5, colframe=black, boxrule=0.5pt, left=2pt, right=2pt, top=2pt, bottom=2pt]
{\fontsize{10}{10}\selectfont

\textbf{$[$System Message]}

You are a specialist evaluator of Arabic essays. Your task is to evaluate the
<\textcolor{blue}{trait\_name}> of the following essay according to the scoring rubric.

Evaluate only the following trait: \\
- <\textcolor{blue}{trait\_name}>: 0--5

Scoring rubric: \\
<\textcolor{blue}{trait\_rubric}>

Do not provide any explanation, reasoning, or intermediate steps. Return only the final score.

Use only the following format: \\
<\textcolor{blue}{trait\_name}>: <0-5> \\

\textbf{$[$User Message]}

 Writing prompt:
<\textcolor{blue}{prompt\_text}>

Student essay:
<\textcolor{blue}{essay\_text}>

After reading the assigned writing prompt and the student essay, return only the score in the following format: \\
<\textcolor{blue}{trait\_name}>: <0-5>

}
\end{tcolorbox}
        \captionof{figure}{The LLM prompt used for the zero-shot scoring baseline. The few-shot setting uses the same system message, followed by five user--assistant demonstration pairs and the target user message. Blue text indicates trait- and example-specific inputs.}
        
\label{fig:zero-shot-prompt}
    \end{minipage}
\end{figure*}

\section{Training and Hyperparameter Details}
\label{app:training-details}

\paragraph{Supervised fine-tuning stage.}
The teacher $\mathcal{T}$ in Equation~\ref{eq:teacher} is Gemma-31B \citep{gemma2026gemma4}. We sample one gold-conditioned demonstration per training essay using a temperature of 0.7. Any generation that fails the validity checks described in Section~\ref{sec:sft} is resampled until a valid demonstration is obtained. Then, 
we fine-tune Qwen-1.7B on the resulting demonstrations using the TRL library\footnote{\url{https://github.com/huggingface/trl}} for four epochs, with a learning rate of $10^{-5}$, an effective batch size of 16, and a maximum sequence length of 5{,}120 tokens. Training uses bfloat16 precision with DeepSpeed\footnote{\url{https://github.com/deepspeedai/DeepSpeed}} ZeRO-2 and gradient checkpointing, and clips gradients at a maximum norm of 1.0.
We evaluate the model at the end of each epoch and select the checkpoint with the highest average of QWK and feedback quality on the development set. The trained Qwen-1.7B$^{\mathrm{SFT}}$ model initializes the RL stage.

\paragraph{Reinforcement learning stage.}


We optimize Qwen-1.7B$^{\mathrm{SFT}}$ using the DAPO implementation in the ms-swift library\footnote{\url{https://github.com/modelscope/ms-swift}} with DeepSpeed ZeRO-2 on two H100 GPUs. The rollout policy and feedback judge run as separate vLLM\footnote{\url{https://github.com/vllm-project/vllm}} servers, each on its own H100 GPU, and are queried by the trainer over HTTP.

For each instance, we sample $G=16$ completions using a temperature of 0.7 and top-$p$ of 0.9. We use a generation batch size of 64, a maximum completion length of 1{,}024 tokens, and dynamic sampling with up to 10 resampling attempts. The DAPO objective uses $\varepsilon_{\mathrm{low}}=0.2$ and $\varepsilon_{\mathrm{high}}=0.28$. We optimize the policy with a learning rate of $10^{-6}$ under a cosine schedule with 5\% warmup.

The KL regularization term uses $\beta=0.01$, and the reference policy $\pi_{\mathrm{ref}}$ is resynchronized with the current policy every 500 steps. Training runs for 4 epochs over each fold's training split. We save and evaluate a checkpoint every 500 steps and select the checkpoint with the highest average of QWK and feedback quality on the development set.

The reward in Equation~\ref{eq:reward} uses $w_{\mathrm{sc}}=1$, $w_{\mathrm{fb}}=1$, and $w_{\mathrm{fmt}}=0.25$. The score reward in Equation~\ref{eq:score} uses $\lambda=0.2$. We also apply an overlong-completion penalty with weight 1.0 over the final 256 tokens before the maximum completion length to discourage truncated feedback. Gemma-31B is used as the judge $\mathcal{V}$ with greedy decoding.


\section{Baselines} \label{app:baselines}
We compare \sysname against prompted LLMs, the SFT model, and SOTA cross-prompt AES systems:
\begin{enumerate}
\item \textbf{Zero-shot (LLM$^{0}$) and few-shot (LLM$^{{fs}}$):}
We evaluate Qwen-1.7B, the student base model, and Gemma-31B, the teacher model, in zero-shot and five-shot settings to assess their inherent scoring ability and the effect of limited in-context demonstrations. For the five-shot setting, we repeat the experiments with three random seeds and report the average to account for variability in example selection. The prompt is shown in Figure~\ref{fig:zero-shot-prompt}.
\item \textbf{Feedback-and-score baseline (Gemma-31B$^{F\rightarrow S}$)}: 
We prompt Gemma-31B zero-shot to generate feedback followed by a score in the format of Equation~\ref{eq:output}, without access to the gold score. This baseline tests whether the trained student can outperform the much larger teacher under the same output format.
\item \textbf{SOTA AES models}:
We compare against the strongest cross-prompt systems evaluated on LAILA: TRATES \citep{eltanbouly-etal-2025-trates} is a trait-specific, rubric-assisted framework that combines LLM-generated trait-specific features with linguistic features, MOOSE \citep{chen-etal-2025-moose} is a mixture-of-experts trait scorer with an AraBERT \citep{antoun-etal-2020-arabert} encoder, and MAPLE \citep{albatarni-etal-2026-maple} is a meta-learning framework. We report the TRATES and MOOSE results from \citet{elbahnasawi-etal-2026-qayyem}, who evaluated both models on LAILA and found them to be the two strongest baselines.
\item \textbf{SFT model (Qwen-1.7B$^{\mathrm{SFT}}$)}:
We compare \sysname with the policy obtained after the SFT stage to measure the additional improvement provided by RL.
\end{enumerate} 

\section{Examples of Generated Feedback}
\label{app:feedback-examples}

Figures~\ref{fig:dev-feedback-example} and~\ref{fig:mec-feedback-example} show one generated output for DEV on P2 and one for MEC on P7, with English translations. In both cases, the model separates strengths from weaknesses, quotes evidence from the essay, and explains why it did not score higher, matching the trait-generic criteria in Table~\ref{tab:checklist}.

Comparing the two outputs shows how the feedback adapts to the trait. In Figure~\ref{fig:dev-feedback-example}, DEV evaluates the essay as a whole, tracing topic relevance, main idea, arguments, and persuasive devices before noting what is missing for a 5, earning an FB$^Q$ of 1 from all four judges. In Figure~\ref{fig:mec-feedback-example}, MEC focuses on surface details, noting paragraph layout before listing misspellings with corrections and punctuation errors. All four judges score it 0.923, deducting only essay-grounded relevance, as in Section~\ref{sec:results-feedback}.

\begin{figure*}[htp]
\centering
\begin{tcolorbox}[colback=gray!5, colframe=black, boxrule=0.5pt, left=6pt, right=6pt, top=5pt, bottom=5pt]
{\footnotesize
\noindent\textbf{DEV (P2)} \hfill \textbf{Gold: 4 \enspace\textbar\enspace Predicted: 4 \enspace\textbar\enspace FB$^Q$: 1.0 (all 4 judges)}\\[4pt]
\noindent\textbf{$[$Original Arabic Output]}
\scriptsize 
\begin{RLtext}
نقاط القوة:

- المضمون مرتبط تماماً بموضوع السؤال، حيث ناقش الطالب قضية وسائل التواصل الاجتماعي من حيث تأثيرها على العلاقات الأسرية والتحصيل الدراسي (وإن كانت في النهاية بالحديث عن التأثير الأسري فقط).

- تتسم الأفكار بالوضوح والتنظيم والتسلسل والترابط؛ فقد بدأ بمقدمة تطرح التساؤل، ثم عرض الإيجابيات والسلبيات بشكل منظم (من الإيجابيات: معرفة العالم، التواصل بين الشعوب، الشهرة، وصلة الرحم، ومن السلبيات: التفكك الأسري، ضياع الوقت، والاقتراب من الحرام)، وانتهى بخاتمة تلخص وجهة نظره.

- ظهرت الفكرة الرئيسة بوضوح (الوسائل \LR{''}سلاح ذو حدين\LR{``})، وارتبطت بها الأفكار الفرعية بشكل منطقي (مثل ربط \LR{''}صلة الرحم\LR{``} بوسائل التواصل الاجتماعي مقابل \LR{''}التفكك الأسري\LR{``}).

- تبنى الطالب موقفاً واضحاً في الختام (\LR{''}أرى أن الفرد يجب عليه أن يخاف ربه\LR{``})، وقدم حججاً متنوعة لدعم هذا الرأي، مثل: \LR{''}وجود وسائل التواصل الاجتماعي أحد أهم أسباب التفكك الأسري\LR{``}، و\LR{''}ساعد الفرد على الإقتراب من الحرام\LR{``}.

- وظف الطالب ثلاثة أساليب إقناعية على الأقل: (الأسئلة البلاغية في المقدمة: \LR{''}فما رأيك في هذا الموضوع؟\LR{``}، الاستشهاد بالواقع: \LR{''}نرى أن هناك من يشتهرون\LR{``}، والخلاصة في الخاتمة: \LR{''}وفي الختام، أرى أن...\LR{``}).
\end{RLtext}
\vspace{-4pt}
\noindent{\color{black!20}\rule{\linewidth}{0.4pt}}
\vspace{2pt}
\begin{RLtext}
نقاط الضعف:

- افتقر النص إلى التنوع المتقدم في الأساليب الإقناعية التي تؤهله للدرجة الكاملة (الدرجة 5)، مثل استخدام الأسئلة البلاغية المتعمدة، أو الجمل الاعتراضية، أو الغموض المتعمد لإثارة ذهن القارئ.

- لم يتم تقديم أدلة قوية أو براهين علمية أو إحصائية تعزز من قوة الحجج المقدمة، بل اكتفى بسرد آراء عامة (مثل قوله: \LR{''}ساعد الفرد على الإقتراب من الحرام\LR{``})، وهو ما جعل بعض الحجج تبدو بسيطة أكثر منها براهين إقناعية مفصلة.

- لم يتم عرض الآراء المختلفة بشكل \LR{''}شامل\LR{``} وعميق، بل جاءت في شكل نقاط سردية بسيطة، بدلاً من تحليل نقدي مفصل لكل وجهة نظر لتعزيز موقفه الشخصي.
\end{RLtext}
\vspace{-4pt}
\noindent{\color{black!20}\rule{\linewidth}{0.4pt}}
\vspace{2pt}
\begin{RLtext}
الأفكار والمضمون: 4
\end{RLtext}
\footnotesize 
\vspace{-2pt}
\noindent{\color{black!55}\rule{\linewidth}{0.5pt}}\\[5pt]
\noindent\textbf{$[$English Translation]}\\[4pt]
\noindent\textbf{Strengths}
\begin{itemize}[leftmargin=1.2em, itemsep=1.5pt, topsep=2pt, parsep=0pt]
    \item The content is directly relevant to the prompt, discussing social media's impact on family relationships and academic achievement (focusing mainly on family impact by the end).
    \item Ideas are clear, organized, and logically sequenced: an opening question, structured pros (knowing the world, cross-cultural communication, fame, maintaining family ties) and cons (family breakdown, wasted time, exposure to forbidden content), and a conclusion summarizing the writer's view.
    \item The main idea (social media as a ``double-edged sword'') is clear, with supporting ideas logically connected to it (e.g., contrasting ``maintaining family ties'' with ``family breakdown'').
    \item The student adopts a clear stance in the conclusion (``I believe a person should be mindful of God'') and supports it with arguments such as ``social media is one of the main causes of family breakdown'' and ``helps lead a person toward what is forbidden.''
    \item Uses at least three persuasive devices: a rhetorical question in the introduction (``So what is your view on this topic?''), real-world observation (``we see people becoming famous''), and a closing summary (``In conclusion, I believe...'').
\end{itemize}
\vspace{2pt}
\noindent{\color{black!20}\rule{\linewidth}{0.4pt}}\\[4pt]
\noindent\textbf{Weaknesses}
\begin{itemize}[leftmargin=1.2em, itemsep=1.5pt, topsep=2pt, parsep=0pt]
    \item Lacks the wider variety of advanced persuasive techniques required for a full score (5), such as deliberate rhetorical devices or parenthetical commentary.
    \item Does not provide strong scientific or statistical evidence to reinforce the arguments, relying instead on general claims (e.g., ``helps lead a person toward what is forbidden'').
    \item Opposing viewpoints are listed as brief points rather than analyzed critically in depth to strengthen the writer's position.
\end{itemize}
\vspace{2pt}
\noindent{\color{black!20}\rule{\linewidth}{0.4pt}}\\[4pt]
\noindent\textbf{Development:} 4
}
\end{tcolorbox}
\caption{Example output generated by \sysname for DEV on P2 (essay ID 20149), showing the original Arabic output and its English translation.}
\label{fig:dev-feedback-example}
\end{figure*}

\begin{figure*}[htp]
\centering
\begin{tcolorbox}[colback=gray!5, colframe=black, boxrule=0.5pt, left=6pt, right=6pt, top=5pt, bottom=5pt]
{\footnotesize
\noindent\textbf{MEC (P7)} \hfill \textbf{Gold: 3 \enspace\textbar\enspace Predicted: 3 \enspace\textbar\enspace FB$^Q$: 0.923 (all 4 judges)}\\[4pt]
\noindent\textbf{$[$Original Arabic Output]}
\scriptsize 
\begin{RLtext}
نقاط القوة:

- المقال منظم في فقرات واضحة ومقسم إلى نقاط (السبب الأول، الثاني...)، مما يسهل عملية القراءة والانتقال بين الأفكار.

- استخدام مقبول لبعض علامات الترقيم مثل الفواصل والنقاط في نهاية الجمل، مما ساعد في تحديد حدود الجمل بشكل عام.

- الهجاء في المجمل مفهوم ولا توجد أخطاء إملائية جسيمة تعيق فهم المعنى الأساسي للنص.
\end{RLtext}
\vspace{-4pt}
\noindent{\color{black!20}\rule{\linewidth}{0.4pt}}
\vspace{2pt}
\begin{RLtext}
نقاط الضعف:

- وجود أخطاء إملائية متكررة في كتابة الهمزات، مثل كتابة \LR{''}اهم\LR{``} بدلاً من \LR{''}أهم\LR{``}، و\LR{''}اداء\LR{``} بدلاً من \LR{''}أداء\LR{``}، و\LR{''}الاوقات\LR{``} بدلاً من \LR{''}الأوقات\LR{``}، و\LR{''}الالكترونيه\LR{``} (بالهاء بدلاً من التاء المربوطة).

- أخطاء في كتابة بعض الكلمات مثل \LR{''}اليل\LR{``} (بدلاً من الليل)، و\LR{''}ضهور\LR{``} (بدلاً من ظهور)، و\LR{''}الاكثر منطقيه\LR{``} (خطأ في التاء المربوطة).

- ضعف في استخدام علامات الترقيم من حيث التنسيق؛ حيث توجد مسافات خاطئة قبل الفواصل (مثال: \LR{''}السهر ،والذي\LR{``})، كما يفتقر النص إلى علامات ترقيم دقيقة في مواضع كثيرة (مثل عدم وضع نقطة بعد \LR{''}السبب الرابع\LR{``} أو \LR{''}السبب الخامس\LR{``}).

- تكرار بعض الأخطاء التي أثرت على دقة الهجاء، مما يجعل التطبيق فعالاً \LR{''}في معظم الأوقات\LR{``} ولكن ليس دقيقاً بشكل كامل، مما منع المقال من الحصول على درجة أعلى (4 أو 5).
\end{RLtext}
\vspace{-4pt}
\noindent{\color{black!20}\rule{\linewidth}{0.4pt}}
\vspace{2pt}
\begin{RLtext}
الإملاء والترقيم والشكل: 3
\end{RLtext}
\footnotesize 
\vspace{-2pt}
\noindent{\color{black!55}\rule{\linewidth}{0.5pt}}\\[5pt]
\noindent\textbf{$[$English Translation]}\\[4pt]
\noindent\textbf{Strengths}
\begin{itemize}[leftmargin=1.2em, itemsep=1.5pt, topsep=2pt, parsep=0pt]
    \item The essay is organized into clear paragraphs and numbered points (``first reason, second...''), making it easy to read and follow across ideas.
    \item Acceptable use of basic punctuation such as commas and sentence-ending periods to mark sentence boundaries.
    \item Spelling is generally intelligible, with no severe errors that obstruct the core meaning of the text.
\end{itemize}
\vspace{2pt}
\noindent{\color{black!20}\rule{\linewidth}{0.4pt}}\\[4pt]
\noindent\textbf{Weaknesses}
{\linespread{1.22}\selectfont
\begin{itemize}[leftmargin=1.2em, itemsep=1.5pt, topsep=2pt, parsep=0pt]
    \item Recurring \emph{hamza} and \emph{taa marbuta} spelling errors, such as writing ``\,\RL{اهم}\,'' instead of ``\,\RL{أهم}\,'', ``\,\RL{اداء}\,'' instead of ``\,\RL{أداء}\,'', ``\,\RL{الاوقات}\,'' instead of ``\,\RL{الأوقات}\,'', and ``\,\RL{الالكترونيه}\,'' (final \emph{haa} instead of \emph{taa marbuta}).
    \item Misspelled words including ``\,\RL{اليل}\,'' (for ``\,\RL{الليل}\,''), ``\,\RL{ضهور}\,'' (for ``\,\RL{ظهور}\,''), and ``\,\RL{الاكثر منطقيه}\,'' (\emph{taa marbuta} error).
    \item Punctuation formatting errors, including misplaced spaces before commas (e.g., ``\,\RL{والذي}\texttt{,}\;\RL{السهر}\,'') and missing punctuation in several places (e.g., no punctuation after ``\,\RL{السبب الرابع}\,'' or ``\,\RL{السبب الخامس}\,'').
    \item Because these errors recur, mechanics are applied effectively ``most of the time'' rather than consistently, preventing the essay from receiving a higher score (4 or 5).
\end{itemize}
}
\vspace{2pt}
\noindent{\color{black!20}\rule{\linewidth}{0.4pt}}\\[4pt]
\noindent\textbf{Mechanics:} 3
}
\end{tcolorbox}
\caption{Example output generated by \sysname for MEC on P7 (essay ID 70456), showing the original Arabic output and its English translation.}
\label{fig:mec-feedback-example}
\end{figure*}

\end{document}